\documentclass[10pt]{article}

\usepackage[utf8]{inputenc}
\usepackage[T1]{fontenc}
\usepackage{helvet}
\usepackage{lmodern}
\usepackage[margin=0.95in]{geometry}
\usepackage{microtype}
\usepackage{amsmath, amssymb, amsthm}
\usepackage{booktabs}
\usepackage{multirow}
\usepackage{pdflscape}
\usepackage{pifont}
\usepackage{graphicx}
\usepackage{xcolor}
\usepackage[super,sort&compress,comma]{natbib}
\usepackage[labelfont=bf,labelsep=none,font=small]{caption}
\usepackage{titlesec}
\usepackage{placeins}
\usepackage{float}
\usepackage[hidelinks]{hyperref}

\titleformat{\section}{\sffamily\large\bfseries}{}{0pt}{}
\titleformat{\subsection}{\sffamily\normalsize\bfseries}{}{0pt}{}
\titlespacing*{\section}{0pt}{14pt plus 2pt minus 2pt}{5pt}
\titlespacing*{\subsection}{0pt}{10pt plus 2pt minus 2pt}{3pt}

\DeclareCaptionLabelFormat{nature}{#1 #2\textbar\ }
\newcommand{\method}{GROVE}

\newcommand{\nd}{\textendash}

\newfloat{algfloat}{htbp}{loa}
\newcounter{algorithm}
\newenvironment{algorithmbox}[2]{%
  \begin{algfloat}[htbp]%
  \centering%
  \begin{minipage}{\linewidth}%
  \refstepcounter{algorithm}%
  \hrule height 0.9pt\vspace{3pt}%
  \noindent\textbf{Algorithm~\thealgorithm\ \textbar}\ #1\vspace{3pt}%
  \hrule height 0.4pt\vspace{5pt}%
  \label{#2}%
  \small%
}{%
  \vspace{4pt}\hrule height 0.9pt%
  \end{minipage}%
  \end{algfloat}%
}

\newcommand{\R}{\mathbb{R}}
\newcommand{\Z}{\mathbb{Z}}
\newcommand{\E}{\mathbb{E}}
\newcommand{\calB}{\mathcal{B}}
\newcommand{\calR}{\mathcal{R}}

\newcommand{\calH}{\mathcal{H}}
\newcommand{\calS}{\mathcal{S}}
\newcommand{\calF}{\mathcal{F}}

\newcommand{\EI}{\mathrm{EI}}
\newcommand{\kTan}{k_{\mathrm{Tan}}}
\newcommand{\kMat}{k_{\mathrm{Mat\acute{e}rn}\text{-}5/2}}

\begin{document}

\noindent{\sffamily\LARGE\bfseries Bayesian optimization of synthesis trees\\without offline pretraining\par}
\vspace{10pt}
\noindent{\sffamily\normalsize
  Alejandro Flores Sep\'ulveda$^{1}$\footnote{ORCID \href{https://orcid.org/0000-0002-4463-6786}{0000-0002-4463-6786}}
  and
  Jean-Louis Reymond$^{1,*}$\footnote{Corresponding author, \href{mailto:jean-louis.reymond@unibe.ch}{\texttt{jean-louis.reymond@unibe.ch}}, ORCID \href{https://orcid.org/0000-0003-2724-2942}{0000-0003-2724-2942}}
\par}
\vspace{4pt}
\noindent{\sffamily\footnotesize $^{1}$Department of Chemistry, Biochemistry and Pharmaceutical Sciences, University of Bern, Freiestrasse 3, 3012 Bern, Switzerland.\par}
\vspace{12pt}

\noindent\textbf{Abstract}\par\vspace{4pt}
\noindent\textbf{%
Molecular design often requires finding promising compounds after only a few hundred evaluations. Restricting the search to synthesis routes introduces a further challenge: choosing compatible reagents from large catalogues with little evidence about which combinations will work. Here we introduce \method, a Bayesian optimizer that uses one Gaussian process to retrieve reagents and guide edits to synthesis trees without offline pretraining. The model uses features of previously scored molecules to identify what a reaction intermediate may still lack. Across 22 molecular optimization tasks, \method\ achieved the highest mean top-10 score after 100 evaluations and the largest mean area under the running top-10 curve at 1,000 and 10,000 evaluations. At 1,000 evaluations, it led every synthesis-constrained comparator on all 22 tasks by area under the curve. Experiments with fixed batch sizes showed that guided reagent retrieval improved sample efficiency. The same optimizer transferred without retuning to six protein docking targets.%
}\par
\vspace{12pt}

Computational molecular design searches for compounds with desired properties such as potency and selectivity. In each round, an optimizer proposes molecules, a scoring function (the oracle) evaluates them and the optimizer uses the results to choose what to test next. Computing a fingerprint similarity takes milliseconds, whereas docking a molecule into a protein can take seconds and synthesizing and testing a compound can take weeks. We focus on what an optimizer can learn within 100 to 1,000 evaluations.

Optimizers such as Graph GA~\cite{jensen2019graphga} and REINVENT~\cite{gao2022pmo} can propose molecules without specifying how to make them. Synthesis-constrained methods instead start with purchasable reagents and assemble them using reaction templates~\cite{gao2022synnet,lo2026synga}. The resulting synthesis tree records the starting materials at its leaves, the reactions at its internal nodes and the product at its root. The tree provides a formal route whose feasibility still requires chemical assessment.

Neural decoders learn to map target molecules to routes from large collections of synthetic pathways~\cite{gao2022synnet,luo2024chemprojector,gao2025synformer,luo2025prexsyn,lee2026reasyn}. Some require retraining when the catalogue changes~\cite{luo2025prexsyn}. Other approaches learn from scores collected during the search, including reaction generative flow networks~\cite{koziarski2024rgfn,cretu2025synflownet,seo2025rxnflow}, tree search~\cite{swanson2024synthemol,swanson2025synthemolrl} and Thompson sampling~\cite{klarich2024thompson}. SynGA and SynGBO search synthesis trees directly without offline pretraining~\cite{lo2026synga}. SynGBO uses a Gaussian process (GP) to guide route evolution through an acquisition function. A separate neural additive model scores individual building blocks to filter the catalogue.

The challenge is to use a small number of product scores to choose among hundreds of thousands of possible reagents. A reagent that works well in one route may add features already present in another intermediate. Can the same model that predicts the score of a complete product also suggest which features to add at an intermediate step?

Here we introduce \method\ (Guided Route Optimization via Vector-indexed Evolution), a CPU-based Bayesian optimizer that uses the fitted GP to search for compatible reagents in the context of each intermediate. It then uses the same model to rank edited synthesis trees and select products for evaluation. We test how much reagent retrieval contributes to sample efficiency, whether the method transfers to protein docking and how search costs change as the catalogue grows to two million building blocks.

\section*{Results}

\subsection*{Guiding Bayesian optimization directly over synthesis trees}

\begin{figure}[htbp]
\centering
\includegraphics[width=\linewidth]{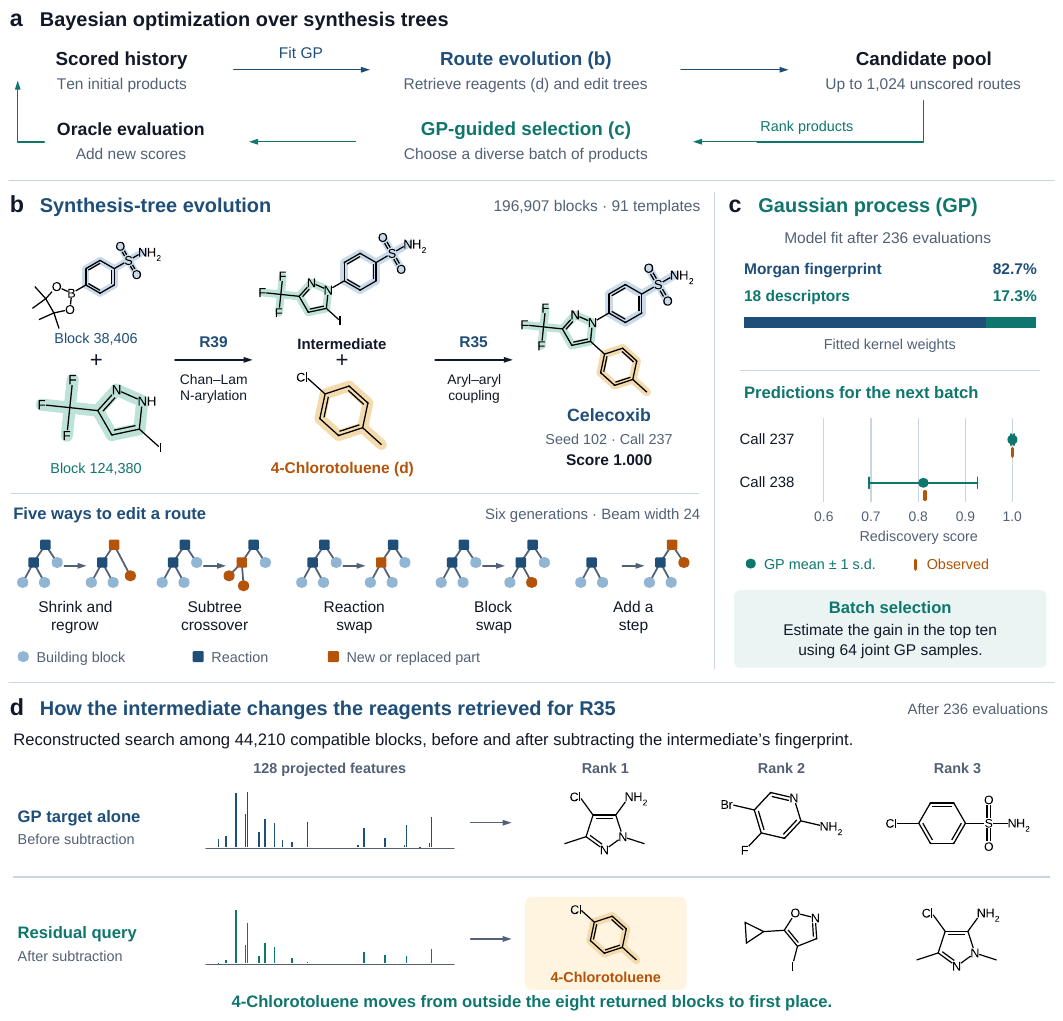}
\caption{\textbf{One Gaussian process guides reagent retrieval and product selection.} \textbf{a}, Each batch of oracle scores updates the Gaussian process (GP). \textbf{b}, The two-step route that recovered celecoxib at call 237 (seed 102). Shading traces atoms from the three building blocks. The diagrams below show the five route edits. \textbf{c}, Kernel weights and predictions from a GP refitted to the first 236 observations. Points and whiskers show posterior means and one posterior s.d. for the next two products. Orange ticks mark their observed scores. \textbf{d}, Reconstructed rankings for the second reaction (R35). Bars show the 128 components of each query. The three highest-ranked reagents are shown for each search.}
\label{fig:overview}
\end{figure}

Each round of \method\ begins with the products scored so far. A GP fitted to these observations guides two decisions: which reagents to try when editing a route and which products to evaluate next (\textbf{Fig.~\ref{fig:overview}a}). Between oracle calls, the optimizer can therefore explore many routes using only predicted scores. We used 196,907 Enamine building blocks and 91 reaction templates, allowing up to five reactions per tree~\cite{lo2026synga}.

A fingerprint counts local structural features of a molecule. To estimate which features to seek, \method\ combines compressed fingerprints of scored products using the fitted GP weights for centered scores. Positive and negative weights allow features shared by high- and low-scoring products to cancel. For the main retrieval query, \method\ rescales the positive part of this vector and subtracts the intermediate's fingerprint. Features already abundant in the intermediate then contribute less to the search. The residual is a heuristic because several features can share a fingerprint bin and reactions can change them.

To search efficiently, \method\ groups building blocks by the reaction roles they can fill and clusters their fingerprints within each role. An inverted-file (IVF) index lets a query inspect only the most relevant clusters. Over six generations, \method\ replaces reagents or reactions, exchanges subtrees, shortens and regrows routes or adds a reaction (\textbf{Fig.~\ref{fig:overview}b}). Forward execution of each reaction in RDKit verifies template compatibility. The candidate pool also retains local edits, random routes and individual building blocks that require no reaction.

The GP compares products using both substructure counts and 18 physicochemical and elemental descriptors (\textbf{Fig.~\ref{fig:overview}c}). An early lower bound on the prior variance encourages exploration when the first products have similar scores. To choose a batch, \method\ estimates how much the candidates would improve the mean score of the ten best products observed so far. It limits each batch to two compounds per nonempty Bemis--Murcko scaffold~\cite{bemis1996frameworks,bemis1999sidechains}.

After ten random starting molecules, \method\ evaluates one product at a time through call 100. It then evaluates pairs in 1,000-call campaigns and batches of ten in separate 10,000-call campaigns. Smaller batches provide more frequent feedback, whereas larger batches reduce the number of GP fits.

To illustrate how the intermediate affects retrieval, we reconstructed the search for the second reaction in the celecoxib route using the first 236 observations (\textbf{Fig.~\ref{fig:overview}d}). We held the reaction role and size penalty fixed. The GP target alone did not return 4-chlorotoluene among the eight retrieved blocks. Subtracting the intermediate's projected fingerprint and setting negative entries to zero placed it first. The recorded route used this reagent at call 237.

\subsection*{Sample efficiency across 22 molecular optimization tasks}

We benchmarked \method\ on the 22 non-degenerate tasks of the Practical Molecular Optimization (PMO) suite~\cite{gao2022pmo,brown2019guacamol} (excluding \texttt{valsartan\_smarts}, where standard optimizers score zero~\cite{lo2026synga}) at 100, 1,000 and 10,000 oracle calls against eleven baselines evaluated in this study (\textbf{Table~\ref{tab:pmo_main}}). 

Every task scores molecules on a $0$--$1$ scale. We track both the \textbf{top-10 score} (mean of the 10 best molecules found so far) and the \textbf{top-10 area under the curve (AUC)} (budget-normalized integral of the running top-10 score on the same $0$--$1$ scale, rewarding early discovery; Methods), averaged across all 22 tasks (traditional $0$--$22$ sums appear in Supplementary Tables~\ref{stab:pertask_100}--\ref{stab:final_10k}).

Hyperparameters were tuned on an 11-task development split (seeds 0--2) and frozen across all 22 confirmation tasks on seeds 100--104 (Supplementary Note~1). Across confirmation runs, \method, SynGBO and SynGA enforce zero duplicate calls and 100\% template-valid routes under the shared 91-template Enamine space; PrexSyn and ReaSyn~v2 retain their native pretrained catalogues and templates, whereas unconstrained baselines provide no synthesis routes.

\begin{table}[htb!]
\centering
\caption{\textbf{Mean performance across all 22 PMO tasks at 100, 1,000 and 10,000 oracle calls.}}
\label{tab:pmo_main}
\resizebox{\linewidth}{!}{%
\begin{tabular}{@{}lccccccc@{}}
\toprule
& & & \textbf{100 calls} & \multicolumn{2}{c}{\textbf{1,000 calls}} & \multicolumn{2}{c}{\textbf{10,000 calls}} \\
\cmidrule(lr){4-4}\cmidrule(lr){5-6}\cmidrule(lr){7-8}
\textbf{Method} & \textbf{Pretrain} & \textbf{Seeds} & \textbf{Top-10 score} & \textbf{Top-10 AUC} & \textbf{Top-10 score} & \textbf{Top-10 AUC} & \textbf{Top-10 score} \\
\midrule
\multicolumn{8}{@{}l}{\textit{Unconstrained optimizers (no synthesis guarantee)}} \\
Graph GA~\cite{jensen2019graphga, gao2022pmo} & None (CPU) & $5^{a}$ & $0.305 \pm 0.003$ & $0.441 \pm 0.001$ & $0.533 \pm 0.003$ & $0.650 \pm 0.010$ & $0.731 \pm 0.012$ \\
GP BO (PMO default)~\cite{gao2022pmo} & None (CPU) & $5^{a}$ & $0.303 \pm 0.003$ & $0.429 \pm 0.021$ & $0.526 \pm 0.034$ & $0.641 \pm 0.015$ & $0.725 \pm 0.016$ \\
REINVENT~\cite{gao2022pmo} & ZINC RNN & $5^{a}$ & $0.311 \pm 0.005$ & $0.418 \pm 0.007$ & $0.537 \pm 0.017$ & $0.684 \pm 0.008^{c}$ & $0.778 \pm 0.007^{c}$ \\
MolGA~\cite{tripp2023molga} & None (CPU) & $5^{a}$ & $0.298 \pm 0.003$ & $0.521 \pm 0.006$ & $0.624 \pm 0.008$ & $0.700 \pm 0.004$ & $0.757 \pm 0.010$ \\
Genetic GFN~\cite{kim2024geneticgfn} & ZINC RNN & $5^{a}$ & $0.307 \pm 0.004$ & $0.484 \pm 0.006$ & $0.607 \pm 0.006$ & $0.719 \pm 0.006^{c}$ & $0.799 \pm 0.010^{c}$ \\
GP BO (2024)~\cite{tripp2024pitfalls} & None (GPU) & $5^{a}$ & $0.545 \pm 0.010$ & $0.654 \pm 0.008$ & $\mathbf{0.763 \pm 0.023}$ & $0.754 \pm 0.021$ & $0.766 \pm 0.023$ \\
f-RAG~\cite{lee2024frag} & Pretrained & $5^{a}$ & $0.513 \pm 0.005$ & $0.579 \pm 0.002$ & $0.662 \pm 0.004$ & $0.730 \pm 0.006$ & $0.781 \pm 0.007$ \\
\midrule
\multicolumn{8}{@{}l}{\textit{Synthesis-constrained optimizers}} \\
SynGA~\cite{lo2026synga} & None (CPU) & $5^{a}$ & $0.313 \pm 0.006$ & $0.456 \pm 0.011$ & $0.546 \pm 0.012$ & $0.607 \pm 0.013$ & $0.660 \pm 0.017$ \\
SynGBO~\cite{lo2026synga} & None (CPU) & $5^{a}$ & $0.449 \pm 0.014$ & $0.571 \pm 0.008$ & $0.701 \pm 0.022$ & $0.746 \pm 0.009$ & $0.780 \pm 0.010$ \\
PrexSyn~\cite{luo2025prexsyn} & Pretrained & $3^{b}$ & $0.310 \pm 0.006$ & $0.392 \pm 0.007$ & $0.535 \pm 0.014$ & $0.724 \pm 0.007^{c}$ & $\mathbf{0.811 \pm 0.008}^{c}$ \\
ReaSyn v2~\cite{lee2026reasyn} & Pretrained & $3^{b}$ & $0.320 \pm 0.007$ & $0.451 \pm 0.006$ & $0.555 \pm 0.014$ & \nd & \nd \\
\textbf{\method\ (ours)} & \textbf{None (CPU)} & $\mathbf{5}^{a}$ & $\mathbf{0.561 \pm 0.030}$ & $\mathbf{0.669 \pm 0.016}$ & $0.760 \pm 0.017$ & $\mathbf{0.781 \pm 0.009}$ & $0.808 \pm 0.010$ \\
\bottomrule
\end{tabular}%
}
\par\vspace{4pt}
\begin{minipage}{\linewidth}\footnotesize
22-task means $\pm$ sample s.d. across complete seeds ($0$--$1$ scale; multiply by 22 for PMO sums) executed under PyTDC v1.1.14 / RDKit 2023.09.6. Bold marks the highest column mean. $^{a}$Seeds 100--104. $^{b}$Seeds 100--102. $^{c}$Early stops held constant to 10,000 calls (Methods). Full per-task tables and paired statistics appear in Supplementary Tables~\ref{stab:pairwise}--\ref{stab:final_10k}.
\end{minipage}
\end{table}

\begin{figure}[htb!]
\centering
\includegraphics[width=\linewidth]{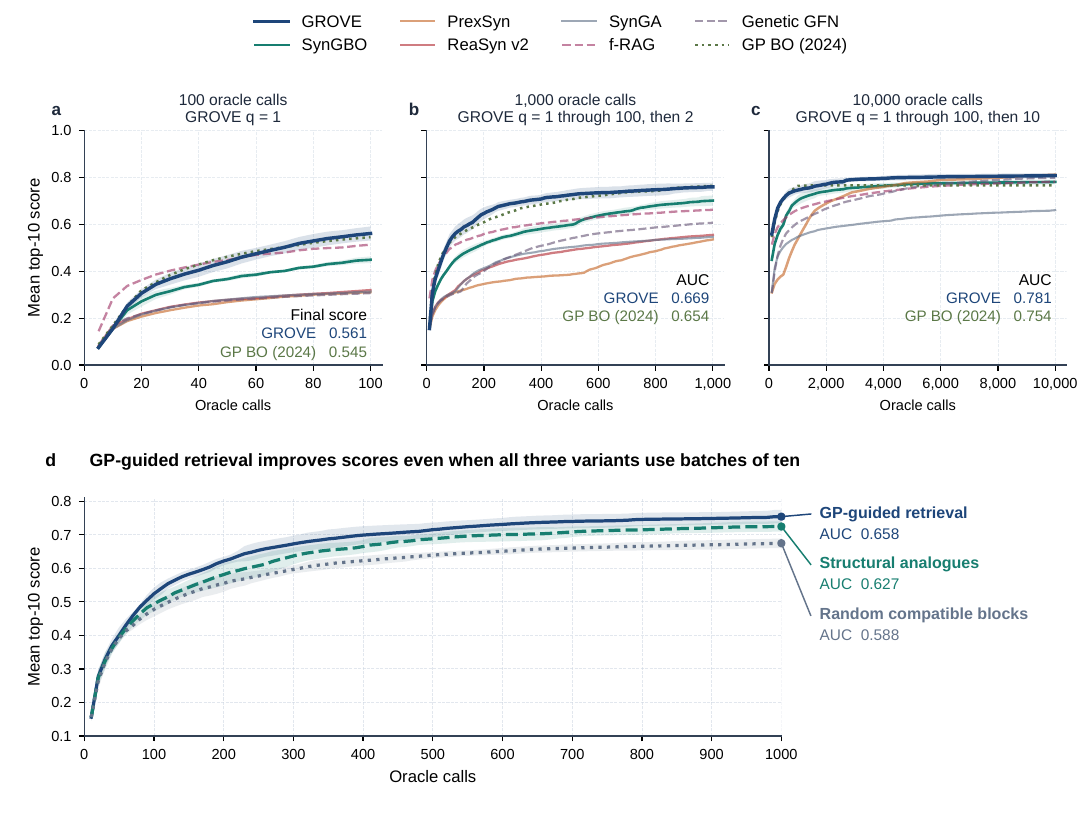}
\caption{\textbf{Sample efficiency across 22 PMO tasks and the contribution of reagent retrieval.} \textbf{a--c}, Mean running top-10 score for synthesis-constrained (solid) and unconstrained (dashed or dotted) optimizers. Labels compare \method\ and GP BO (2024) by final score in \textbf{a} and normalized area under the curve (AUC) in \textbf{b,c}. The batch size $q$ excludes the ten initial molecules. \textbf{d}, Mean running top-10 scores for three retrieval strategies starting from the same ten molecules per task and seed, with $q=10$ throughout the search. Curves average 22 tasks within each seed and then five seeds (three for PrexSyn and ReaSyn v2). Shading indicates one sample s.d. across seed means for \method\ and SynGBO in \textbf{a--c} and all three variants in \textbf{d}. ReaSyn v2 was evaluated through 1,000 calls.}
\label{fig:pmo_curves}
\end{figure}

After 100 evaluations, \method\ had the highest mean top-10 score ($0.561$), close to unconstrained GP BO (2024) ($0.545$). It exceeded SynGBO ($0.449$) on all 22 tasks (\textbf{Fig.~\ref{fig:pmo_curves}a} and Supplementary Table~\ref{stab:pertask_100}).

At 1,000 evaluations, \method\ achieved a higher top-10 AUC than every synthesis-constrained baseline on every task. Compared with SynGBO, the mean AUC increased from $0.571$ to $0.669$, and \method\ also led on final score on 18 of 22 tasks (\textbf{Fig.~\ref{fig:pmo_curves}b}). The AUC advantage persisted on the 11 tasks held out during tuning (Supplementary Note~1). Against GP BO (2024), paired confidence intervals included zero for both AUC and final score (Supplementary Table~\ref{stab:pairwise}).

Over 10,000 evaluations, \method\ retained the highest mean AUC ($0.781$ versus $0.754$ for GP BO (2024)). PrexSyn reached a slightly higher mean final score ($0.811$ versus $0.808$). The difference in AUC reflects earlier discovery of high-scoring products by \method (\textbf{Fig.~\ref{fig:pmo_curves}c} and Supplementary Tables~\ref{stab:pertask_1k}--\ref{stab:final_10k}).

\subsection*{How reagent retrieval improves sample efficiency}

Does \method\ benefit simply from updating its model more often than SynGBO? We fixed the batch size at ten and started three variants of \method\ from the same ten molecules as SynGBO for each task and seed. At this batch size, \method\ retained 89\% of its mean AUC advantage over SynGBO. The estimated difference between the default and fixed schedules was $+0.011$ (paired 95\% confidence interval $-0.014$ to $+0.036$).

With batches of ten, GP-guided retrieval led both alternatives by call 100 and retained the lead through call 1,000 (\textbf{Fig.~\ref{fig:pmo_curves}d}). Mean AUC rose from $0.588$ with uniform sampling to $0.627$ with structural analogues and $0.658$ with guided retrieval. The final comparison tests GP weighting and queries based on features missing from the intermediate together (Extended Data Table~\ref{edtab:ablations} and Supplementary Table~\ref{stab:pairwise}).

\subsection*{Direct transfer to a 3D docking benchmark without tuning}

We tested transfer to three-dimensional protein docking without retuning. We evaluated \method, SynGBO and SynGA on six LIT-PCBA targets~\cite{trannguyen2020litpcba} using UniDock~\cite{yu2023unidock}. Each method maximized a combination of the Vina docking score $V$ and the quantitative estimate of drug-likeness (QED), $0.5\,\mathrm{QED} + 0.05\max(-V,0)$~\cite{lo2026synga}.

\begin{figure}[!htbp]
\centering
\includegraphics[width=\linewidth]{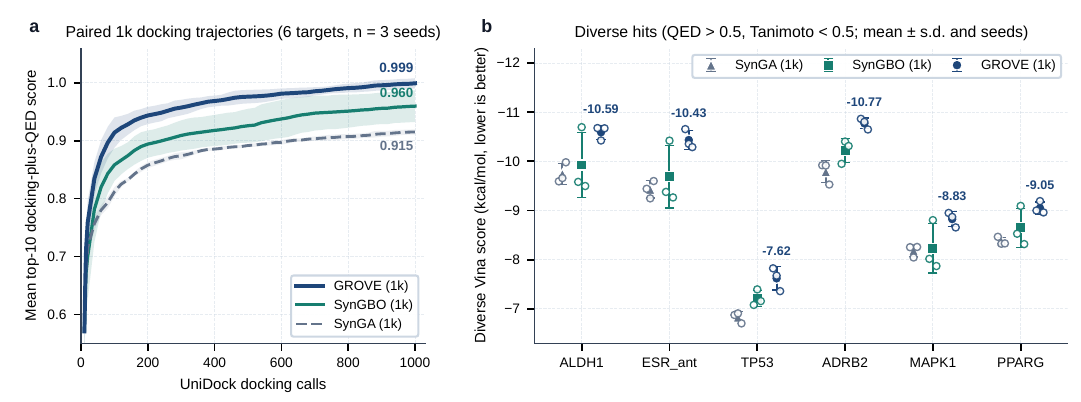}
\caption{\textbf{Direct transfer to a 3D docking-plus-QED benchmark across six LIT-PCBA targets.} Paired 1,000-call UniDock evaluation over \texttt{ALDH1}, \texttt{ESR\_ant}, \texttt{TP53}, \texttt{ADRB2}, \texttt{MAPK1} and \texttt{PPARG} ($n = 3$ random runs per target, 54 runs total, 100\% template-valid synthesis routes, shared 50-heavy-atom cap). \textbf{a}, Mean top-10 docking-plus-QED score from call 10 through 1,000 (shaded bands show mean $\pm$ 1 sample s.d. across three six-target seed averages for all three methods). \textbf{b}, Diverse Vina score (kcal/mol; more negative indicates stronger docking score, inverted y-axis) across up to 100 diverse drug-like candidates ($\mathrm{QED} > 0.5$, RDKit path Tanimoto $< 0.5$), showing paired means $\pm$ sample s.d. (filled markers with whiskers) and individual runs (open circles).}
\label{fig:docking}
\end{figure}

After 100 calls, \method\ reached a mean top-10 score of $0.914$, close to SynGA's $0.915$ after 1,000 calls. At 1,000 calls, \method\ led both comparators in all 18 paired target--seed runs (\textbf{Fig.~\ref{fig:docking}a}).

To assess whether the gains extended across distinct structures, we averaged Vina scores over up to 100 compounds per run with $\mathrm{QED}>0.5$ and pairwise fingerprint similarity below $0.5$. \method\ filled all 100 slots in every run and gave more negative mean scores on all six targets (\textbf{Fig.~\ref{fig:docking}b}). Across targets, the means were $-9.55$\,kcal/mol for \method\ and $-8.99$\,kcal/mol for SynGBO (Extended Data Table~\ref{edtab:docking}).

When we ranked all evaluated molecules solely by Vina score, SynGA led \method\ on the top ten ($-11.21$ versus $-11.04$\,kcal/mol). Its selected molecules were heavier and more lipophilic (Extended Data Table~\ref{edtab:physchem}).

\FloatBarrier
\subsection*{Compute trade-offs and million-block catalogue scaling}

\begin{figure}[htb!]
\centering
\includegraphics[width=\linewidth]{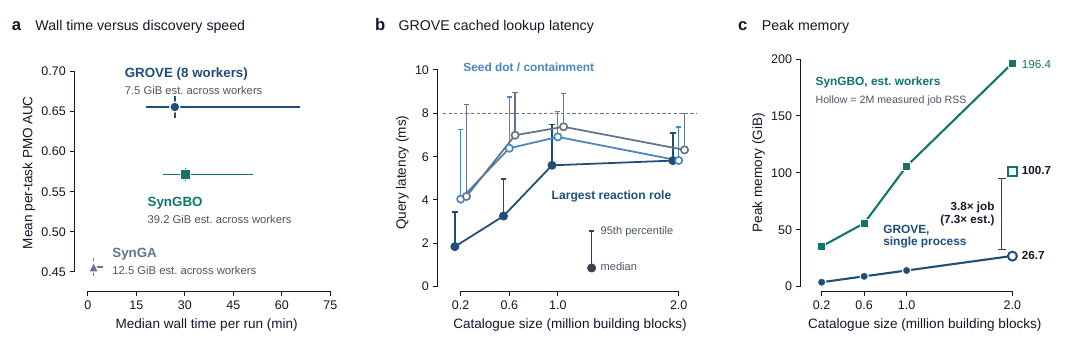}
\caption{\textbf{Measured runtime and computational catalogue-size scaling.} \textbf{a}, 22-task mean top-10 AUC versus median wall time per run for 8-worker CPU \method, multi-worker SynGBO (4 outer / up to 9 worker processes) and multi-worker SynGA at 1,000 calls (five random runs; vertical error bars show sample s.d. across complete 22-task seed averages, horizontal whiskers span min--max run wall time and annotations give maximum estimated concurrent worker memory on a common estimator). \textbf{b}, \method\ cached single-core CPU lookup latency across 200 catalogue queries, showing median (circles) and 95th-percentile (capped needles) latency for the largest reaction role (filled navy), starting-block dot-product queries (open blue) and starting-block containment queries (open slate) from $196{,}907$ Enamine blocks to $2{,}000{,}000$ standardized blocks. \textbf{c}, Estimated peak concurrent worker memory (filled markers) and 2M Slurm job-level peak RSS (hollow markers: $26.7$ versus $100.7$\,GiB, $3.8\times$ lower) versus block count for single-process \method\ versus multi-worker SynGBO ($n = 3$ seeds across three PMO tasks at 1,000 calls; Methods).}
\label{fig:pareto_scale}
\end{figure}

Frequent GP updates incur a runtime cost when the oracle is fast. Across 110 runs of 1,000 calls, parallelizing route proposals reduced median wall time from $106.5$ minutes with one process to $26.9$ minutes with eight workers. Mean top-10 AUC was $0.669$ and $0.655$, respectively (Extended Data Table~\ref{edtab:compute}). The eight-worker configuration finished slightly faster than multi-worker SynGBO and used about one-fifth as much estimated concurrent memory (\textbf{Fig.~\ref{fig:pareto_scale}a}).

To test computational scaling, we expanded the Enamine catalogue with enumerated GDB-13s molecules matching at least one reaction template~\cite{buehler2023gdb13s}. At two million blocks, building the index took $459$\,s. Once cached, the 95th percentile of single-core lookup time remained below $8$\,ms for all three query types (\textbf{Fig.~\ref{fig:pareto_scale}b}).

Peak job memory reached $26.7$\,GiB for single-process \method\ and $100.7$\,GiB for multi-worker SynGBO (\textbf{Fig.~\ref{fig:pareto_scale}c}). The lower memory use came with longer wall times at this scale. As the catalogue grew from $598{,}872$ to two million blocks, median CPU time for \method\ changed little ($167.0$ to $163.1$\,min). Its mean AUC exceeded SynGBO's at all four catalogue sizes on the three tasks tested (Extended Data Table~\ref{edtab:scale}).

\subsection*{Chemical space and synthesis routes}

\begin{figure}[htb!]
\centering
\includegraphics[width=\linewidth]{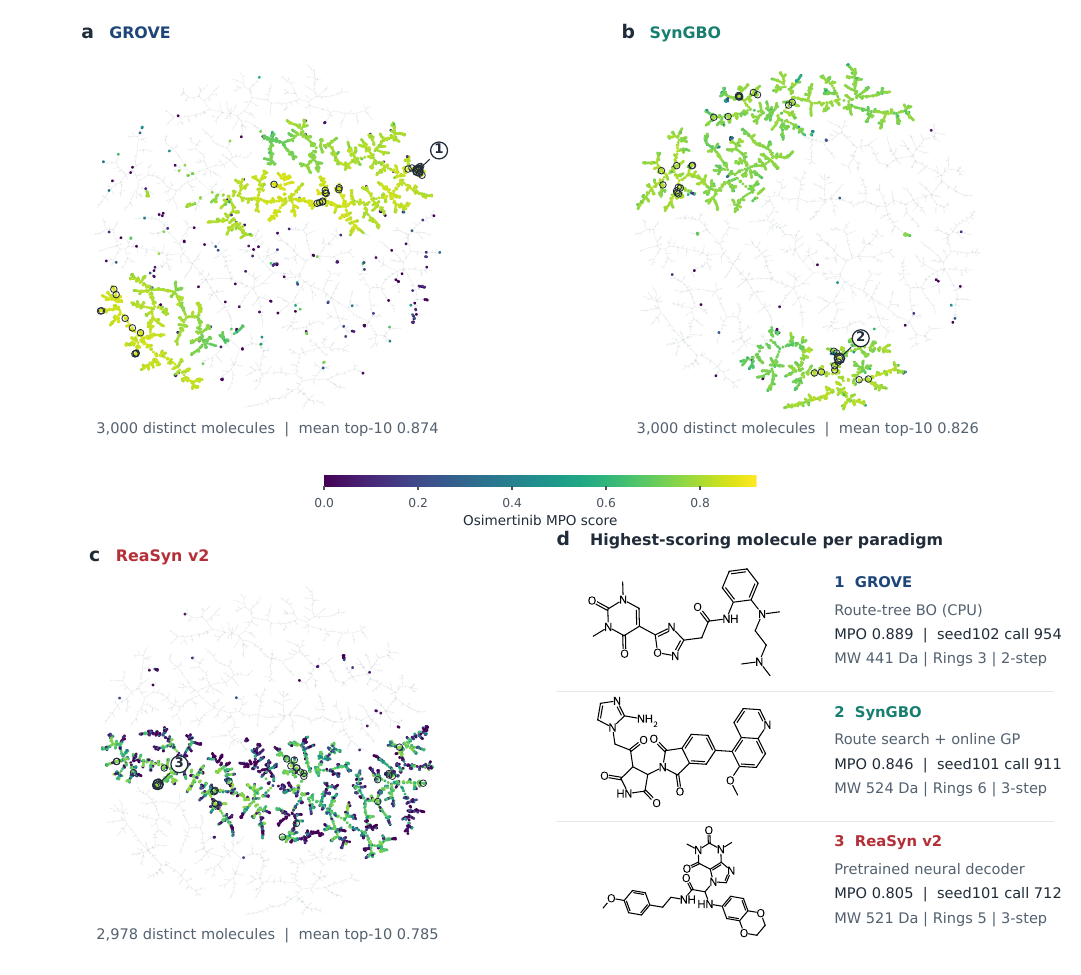}
\caption{\textbf{Chemical-space exploration across synthesis-constrained paradigms on \texttt{osimertinib\_mpo}.} Shared TMAP2 minimum spanning tree over all 8,945 distinct molecules from 9,000 matched-seed evaluations (seeds 100--102, 1,000 calls per run), colored by recorded \texttt{osimertinib\_mpo} score with each run's final top-10 molecules outlined in black. \textbf{a}, \method\ (3,000 distinct molecules, matched three-seed mean top-10 score $0.874$). \textbf{b}, SynGBO (3,000 distinct molecules, mean top-10 score $0.826$). \textbf{c}, ReaSyn~v2 (2,978 distinct molecules, mean top-10 score $0.785$). \textbf{d}, Highest-scoring observed molecule per paradigm with numbered map locations, route lengths and molecular descriptors; molecule~1 (\method, seed 102, call 954, score $0.889$) corresponds to the two-step route in Extended Data Fig.~\ref{edfig:chemistry_routes}b. Point colors average repeated scores within each method. Edges connect structurally similar molecules (Methods).}
\label{fig:chemistry}
\end{figure}

We placed the 8,945 distinct products evaluated on the osimertinib task on a shared TMAP2 tree~\cite{flores2026tmap2}. Each branch connects molecules with similar fingerprints. Comparing the same positions across \textbf{Fig.~\ref{fig:chemistry}a--c} shows that \method\ explored high-scoring branches in the upper right, SynGBO populated the upper left and ReaSyn v2 concentrated in the lower half.

The branches also differed in molecular weight and ring count (Extended Data Fig.~\ref{edfig:tmap_properties}). The reference drug weighs $500$\,Da. Across all evaluations, mean molecular weight was $491$\,Da for \method, $623$\,Da for SynGBO and $317$\,Da for ReaSyn v2. The highest-scoring product from each method is shown in \textbf{Fig.~\ref{fig:chemistry}d}.

Across all 22 tasks, the top ten products from \method\ and unconstrained GP BO (2024) had similar mean molecular weights. The products from \method\ spanned more distinct scaffolds per set ($5.43$ versus $3.35$) and had a lower mean synthetic accessibility score ($3.79$ versus $4.26$, where lower indicates easier predicted synthesis, Extended Data Table~\ref{edtab:physchem}).

Inspecting saved routes confirms both chemical relevance and the blind spots of 2D benchmarks (\textbf{Extended Data Fig.~\ref{edfig:chemistry_routes}}). On celecoxib rediscovery, \method\ recovers exact celecoxib in four of five runs, earliest at call 147 via two-step Chan--Lam $N$-arylation (\texttt{R39}) and aryl--aryl coupling (\texttt{R35}), and at call 237 via direct route evolution (\textbf{Fig.~\ref{fig:overview}b}). In all five runs, a pyrazole regioisomer with swapped aryl groups also scored $1.000$. A maximum score alone therefore cannot establish rediscovery (Extended Data Fig.~\ref{edfig:chemistry_routes}d).

On \texttt{osimertinib\_mpo} and \texttt{drd2}, \method\ similarly constructs compact two-step routes via standard couplings and cyclizations (\texttt{R41}, \texttt{R24}, \texttt{R0}, \texttt{R73}). Route inspection also highlights limits of the 91-template set: \texttt{R35} and \texttt{R73} encode halide--halide cross-couplings difficult to control selectively at the bench, and \texttt{R24} compresses 1,2,4-oxadiazole formation into a single step.

Across all 110 confirmation runs at 1,000 calls, mean route length adapts from $1.12$ steps on \texttt{qed} to $4.79$ on \texttt{gsk3b}; $81.4\%$ of top-10 molecules originate from route-tree evolution, $15.5\%$ from local edits and $3.1\%$ from zero-step block lookup, with a median top-100 dominant scaffold share of $15.0\%$.

\section*{Discussion}

A score for a complete molecule can guide decisions about individual reagents. In \method, the GP uses past evaluations to suggest features to add to an intermediate and to assess the resulting products. The matched-batch experiments show that structural retrieval improves on random compatible sampling and that conditioning retrieval on the search history provides an additional gain. This gives a practical way to search synthesis trees without training a neural decoder for each catalogue.

Four practical limitations remain on the path to routine medicinal chemistry. First, forward template matching over commercial building blocks guarantees formal route validity rather than bench yield or selectivity. Standard benchmark template sets admit difficult halide--halide cross-couplings (\texttt{R35}, \texttt{R73}) and compressed multi-reagent ring closures (\texttt{R24}) that require chemist vetting for selectivity, protecting groups and reaction conditions~\cite{lo2026synga}. Like prior template-based benchmarks~\cite{lo2026synga, gao2025synformer}, our protocol omits stereochemistry during route planning and 2D evaluation; carrying chiral building-block tags alongside stereochemistry-aware templates and chiral fingerprints such as MAP4C~\cite{orsi2024map4c} is a natural extension for 3D targets. Likewise, 2D fingerprint oracles can assign identical maximum scores to distinct regioisomers, and docking scores remain proxies requiring physical synthesis and biological testing~\cite{swanson2024synthemol, gao2022pmo}. Integrating reaction-condition predictors or synthetic-feasibility filters directly into route evolution is a logical next step.

Second, frequent model updates can dominate runtime for inexpensive oracles. Parallelizing route proposals reduced wall time on PMO. For GPU-backed docking, even single-process \method\ finished faster than multi-worker SynGBO (Extended Data Table~\ref{edtab:docking}). When many evaluations can run in parallel, batches of ten provide a way to reduce the number of model fits while preserving most of the observed gain over SynGBO.

Third, the cost of factorizing the GP covariance matrix grows cubically with the number of training molecules. For the 10,000-call campaigns we limited each fit to 1,000 molecules, combining high-scoring products with a sample of earlier evaluations. Approximate solvers could allow more of the history to inform uncertainty estimates.

Fourth, the two-million-block test measures computational scaling with enumerated molecules from GDB-13s~\cite{buehler2023gdb13s}. It does not establish how much a larger commercial catalogue would improve discovery. Because a change of catalogue requires rebuilding the search index but no neural retraining, the same optimizer could be used to test which additions to a reagent collection expand the set of accessible high-scoring products.

\section*{Methods}

\subsection*{Problem formulation and synthesis-tree space}

A synthesis tree combines building blocks from a catalogue $\calB$ using reaction templates from $\calR$. We used 196,907 Enamine blocks, 13 unimolecular and 78 bimolecular templates and at most five reaction nodes per tree~\cite{lo2026synga}. Forward execution in RDKit yields a canonical non-isomeric product SMILES. On PMO we apply caps of 1,000\,Da and 1,000 heavy atoms. Different trees can yield the same product, so \method\ checks uniqueness at the product level before requesting an oracle evaluation.

After $t$ calls, the top-10 score $\bar y_{10}(t)$ is the mean of the ten highest scores observed so far, padding with zeros when $t<10$. We start at zero and integrate this score by the trapezoidal rule at intervals of 100 calls, then divide by the evaluation budget $B$~\cite{lo2026synga}. At 100 calls the grid has only two points, so the normalized area equals half the final score. We therefore report the final score alone at this budget.

\subsection*{Multi-view Gaussian process surrogate and variance floor}

We represent each molecule $x$ by its 2,048-dimensional radius-2 count Morgan fingerprint $c(x) \in \Z_{\ge 0}^{2048}$ computed with RDKit (v2023.09.6)~\cite{rogers2010ecfp} and 18 population-standardized physicochemical and elemental descriptors $z(x) = (d(x) - \mu_d)/\sigma_d \in \R^{18}$ computed on the selected training subset. Those 18 descriptors are molecular weight, $\log P$, topological polar surface area, hydrogen-bond donor and acceptor counts, rotatable bonds, aromatic ring count, aliphatic ring count, heavy-atom count and elemental counts of C, H, N, O, S, F, Cl, Br and P (standard deviations below $10^{-3}$ are replaced with $1$). The unit-variance kernel combines fingerprint similarity with smooth property similarity,
\begin{equation}
\label{eq:kernel}
k(x, x') = (1 - w)\,\kTan\bigl(c(x), c(x')\bigr) + w\,\kMat\!\left(\frac{\|z(x) - z(x')\|_2}{\sqrt{18}\,\ell}\right),
\end{equation}
where $\kTan(c,c')=\sum_j\min(c_j,c'_j)/\sum_j\max(c_j,c'_j)$ is the count-Tanimoto (MinMax) similarity~\cite{ralaivola2005graph}. We compute it exactly by sparse unary expansion. The second term uses the unit-variance Mat\'ern kernel with smoothness $5/2$ and length scale $\ell$~\cite{rasmussen2006gpml}. Limiting $w$ to $[0,0.40]$ assigns at least 60\% of the weight to fingerprints.

We fit the model to all observations up to 1,000 products. Thereafter we retain the 256 highest-scoring products and select 744 evenly spaced entries from the remaining history in evaluation order. We estimate a constant mean, signal and noise variances, $w$ and $\ell$ by penalized marginal likelihood. The fitted mean is used only during parameter estimation. For prediction we set the prior mean to zero. To maintain exploration when early scores vary little, we impose a lower bound on the signal variance before computing the posterior~\cite{tripp2024pitfalls}. Supplementary Note~3 gives the fitting procedure and variance bounds.

\subsection*{Clipped top-10 acquisition and scaffold-capped batch selection}

A product improves the running top-10 score only if it displaces the tenth-best observed score $\tau$ after clipping scores to $[0,1]$. Let $F(x)\sim\mathcal{N}(\mu(x),s^2(x))$ denote the latent GP prediction and $Y(x)=\mathrm{clip}(F(x),0,1)$. Since $0\leq\tau\leq1$, clipping removes the contribution above one from the usual expected improvement (EI). The expected gain in the mean of the ten best scores is

\begin{equation}
\label{eq:acq}
\alpha(x) = \frac{1}{10}\,\E\bigl[\max(Y(x) - \tau,\, 0)\bigr] = \frac{1}{10}\bigl(\EI(x; \tau) - \EI(x; 1)\bigr),
\end{equation}
where $\EI(x;c)=\E[\max(F(x)-c,0)]$ is evaluated analytically under the Gaussian posterior. We maximize $\alpha$ directly for a single unreserved evaluation.

For a batch of size $q$, we first reserve a set $R$ for global exploration. We rank the other candidates by $\alpha$ and keep the first 64 or all candidates if fewer are available. We extend this shortlist $\calS$ with eligible candidates if needed to fill the batch. We draw $M=64$ joint posterior samples over $\calS\cup R$ and clip each score to $[0,1]$~\cite{balandat2019botorch}. We reuse these draws throughout batch selection. Let $I_0$ contain the ten best observed scores and $Y_A^{(m)}$ the scores drawn for molecules in $A$. Write $S_{10}$ for the sum of the ten largest entries of a multiset, counting ties separately, and $\uplus$ for multiset addition. The additional gain from selecting $Q\subseteq\calS$ after reserving $R$ is

\begin{equation}
\label{eq:batch}
\alpha_{\mathrm{batch}}(Q) = \frac{1}{10M}\sum_{m=1}^{M}\left(S_{10}(I_0 \uplus Y^{(m)}_{R \cup Q}) - S_{10}(I_0 \uplus Y^{(m)}_R)\right).
\end{equation}
At each step we add the eligible candidate with the greatest marginal gain and update the tenth-best score in each draw. If all gains are zero, we minimize the maximum kernel similarity to products already selected or reserved, taking the first eligible candidate if neither set contains a product. We stop after $q-|R|$ additions or when no eligible candidates remain. Each nonempty Bemis--Murcko scaffold may occur at most twice in the batch, including $R$. Acyclic products are uncapped~\cite{bemis1996frameworks,bemis1999sidechains}.

\subsection*{Reagent retrieval by reaction role}

To retrieve compatible building blocks in bounded time across large libraries, we project each 2,048-dimensional count fingerprint through a seeded balanced nonnegative hash $P \in \{0, 1\}^{2048 \times 128}$ (16 count bins per bucket) into $\tilde{c}(x) = P^\top c(x) \in \R_{\ge 0}^{128}$ preserving $\|\tilde{c}(x)\|_1 = \|c(x)\|_1$. Reaction roles $(r, p)$ with $N_{r,p} \le 14$ compatible blocks are scanned directly. Larger roles run Euclidean MiniBatchKMeans on unit block vectors $u_b = \tilde{c}(b)/\|\tilde{c}(b)\|_2$ into $C = \min\bigl(N_{r,p},\, \mathrm{clip}(\lfloor 2\sqrt{N_{r,p}}\rfloor, 16, 4096)\bigr)$ clusters, followed by centroid unit-normalization and cosine assignment. Each query probes at most $n_{\mathrm{probe}} = 48$ clusters and scans at most $M_{\max} = 32{,}768$ vectors; at fixed hash dimension and returned count $k$, warm lookup work is $O(C + M_{\max})$ (bounded independently of catalogue size once $C$ reaches $4{,}096$).

The GP predicts scores for complete products, whereas retrieval requires a vector in the space of building blocks. We reuse the factorization of the training covariance to weight the observed products. For retrieval we center the training scores $y$ at their sample mean $\bar y$, so a common shift of all scores cancels for fixed covariance. We divide each projected fingerprint by its total count so that a large product does not contribute more simply because it contains more features. For $n_{\mathrm{tr}}$ training products, with $K_{ij}=k(x_i,x_j)$ from Eq.~\ref{eq:kernel}, signal variance $\sigma_f^2$ and noise variance $\sigma_n^2$, we compute

\begin{equation}
\label{eq:ivf}
\tilde{d} = \sum_{i=1}^{n_{\mathrm{tr}}} \beta_i\,\frac{\tilde{c}(x_i)}{\max(\|c(x_i)\|_1, 1)},
\qquad
\beta = (\sigma_f^2 K + \sigma_n^2 I)^{-1}(y - \bar{y}\mathbf{1}),
\qquad
d_{\mathrm{GP}} = \frac{\tilde{d}}{\|\tilde{d}\|_2},
\end{equation}
The coefficients $\beta_i$ depend on correlations between training products as well as their scores. We use the resulting direction as a heuristic for ranking reagents. If no component of $\tilde d$ exceeds $10^{-9}$, we replace it before normalization by the mean of the unit projected fingerprints of the highest-scoring training products (Supplementary Note~3).

The second step accounts for features already present in the route. For route growth, $x_{\mathrm{ctx}}$ is the projected fingerprint of the intermediate. For leaf replacement, we approximate the remaining context by subtracting the old leaf's projected counts from those of the complete product and setting negative entries to zero. This is an approximation because reactions can change the features contributed by the leaf.

For the GP-guided query (probability $0.75$), we keep the positive components of $d_{\mathrm{GP}}$ and rescale them to a target norm 25\% larger than the context norm, with a minimum of one. Subtraction then downweights features that the context already supplies. Taking the positive part elementwise gives the query

\begin{equation}
\label{eq:evo_query}
q_{\mathrm{evo}}(x_{\mathrm{ctx}}) = \max\!\left(\frac{\max(1.25\|x_{\mathrm{ctx}}\|_2,\, 1.0)}{\|d_+\|_2}\,d_+ - x_{\mathrm{ctx}},\, 0\right),
\qquad
d_+ = \max(d_{\mathrm{GP}},\, 0),
\end{equation}
If the residual norm is at most $10^{-12}$, we use $d_+$. With probability $0.25$ we instead choose a product uniformly from the first six beam entries (or all if fewer). For its projected fingerprint $e$ we use $\max(e-x_{\mathrm{ctx}},0)$, reverting to $e$ if the residual vanishes. We normalize each query to unit length (denoted by $\mathrm{norm}$ below) before ranking compatible blocks by dot product with $u_b$, with a penalty for deviations from the target fingerprint count. Supplementary Note~3 specifies this penalty and the separate queries for single-block products.

\subsection*{Route evolution and evaluation schedule}

After initialization, each round permits 3,200 RDKit reaction calls. Unimolecular trials cost one call and bimolecular trials cost two. Fully reserved rounds skip evolution, leaving 531 active rounds out of 540 at the default 1,000-call budget. Direct synthesis-tree evolution runs six generations (beam width 24, budget 2,680 reaction calls) seeded from up to 16 observed molecules (10 highest-scoring plus 6 structurally diverse) and four fresh random global routes, drawing on template-aware tree evolution~\cite{lo2026synga} and whole-pathway refinement~\cite{lee2026reasyn}. Each generation reserves up to half the beam for new offspring and cycles through four criteria, each scaled to $[0,1]$ within the candidate pool: acquisition, $\mu + 0.75s$, $\mu + 1.5s$ and $\mu$, subtracting $0.25$ times the maximum count-Tanimoto similarity to already selected beam members under a cap of two trees per nonempty Bemis--Murcko scaffold. 

Five tree-editing operators receive initial per-generation allowances with unspent budget redistributed across operators: (1) shrink and regrow (20\%, extracting internal subtrees and leaves at zero reaction cost and extending them one IVF-guided step); (2) subtree crossover and grafting (25\%, joining compatible subtrees across beam trees or grafting donor subtrees with upward re-execution); (3) internal reaction swap (15\%, replacing an internal template on identical child subtrees); (4) guided leaf swap (20\%, replacing up to three leaves per tree using four guided $\hat{q}_{\mathrm{evo}} = \mathrm{norm}(q_{\mathrm{evo}})$ and four local-analog $\mathrm{norm}(0.85\,u_{\mathrm{leaf}} + 0.15\,\hat{q}_{\mathrm{evo}})$ candidates); and (5) guided growth (20\%, appending one compatible reaction with a soft size penalty).

Algorithm~\ref{alg:grove} summarizes the outer optimization loop. We reserve random exploration slots on oracle calls $20,30,\ldots,100$ and every 20th call thereafter. Fresh candidates from route-tree evolution (2,680 calls), local refinement around up to eight top observed molecules (200 calls), global sampling (320 calls) and eight zero-step single-block queries merge into a persistent unscored frontier $\calF$ pruned to at most 1,024 trees (768 top acquisition, up to 16 random candidates per proposal channel and random fill) before batch selection. The default schedule uses singletons after the ten founders through call 100, then pairs for the 1,000-call benchmark or batches of ten for the 10,000-call benchmark. In the matched-batch experiment, batches of ten start immediately after the founders. Supplementary Table~\ref{stab:hparams} summarizes the default settings.

\begin{algorithmbox}{\method\ outer optimization loop}{alg:grove}
\textbf{Input} Building blocks $\calB$, templates $\calR$, at most $L_{\max} = 5$ reaction nodes per tree, oracle $f$, budget $B$ and batch schedule $q(n)$.\\
\textbf{Initialize} Build or load cached role-scoped IVF index over $(\calB, \calR)$. Sample valid founder trees with 10 distinct products, evaluate with $f$ and store scored history $\calH$ and route archive $\mathrm{retro}$.
\begin{enumerate}
  \item \textbf{while} $|\calH| < B$ \textbf{do}
  \item \quad Fit the multi-view GP surrogate (Eq.~\ref{eq:kernel}) on $\calH$ (up to 1,000 points) with the variance floor in Supplementary Note~3.
  \item \quad Set $q = \min(q(|\calH|), B-|\calH|)$. Sample global random routes (320 reactions) and select the reserved set $R$ for scheduled calls $20, 30, \dots, 100, 120, \dots$.
  \item \quad Set $Q=\varnothing$. \textbf{If} $|R| < q$ \textbf{then}
  \item \quad \quad Compute the GP-contrastive query vector $d_{\mathrm{GP}}$ (Eq.~\ref{eq:ivf}) and run 8 zero-step full-catalogue single-block queries.
  \item \quad \quad Seeded from top observed molecules and fresh global trees, run 6 generations of route evolution using Eq.~\ref{eq:evo_query} (beam width 24, 2,680 reactions across the 5 operators).
  \item \quad \quad Run local refinement (200 reactions) around top observed molecules.
  \item \quad \quad Merge unreserved candidates from all channels into the persistent unscored frontier $\calF$ and prune to at most 1,024 trees (768 top acquisition + channel-stratified and random fill).
  \item \quad \quad Select at most $q-|R|$ additional molecules $Q$ from a shortlist of $\calF\setminus R$ by maximizing Eq.~\ref{eq:batch} greedily, accounting for scaffold occupancy in $R$. For an unreserved singleton, maximize Eq.~\ref{eq:acq} directly. If slots remain, retry with fresh random routes when the reaction budget permits, then fill any gaps with valid blocks under the same cap.
  \item \quad \textbf{end if}
  \item \quad Evaluate the full batch $R\cup Q$ with oracle $f$, update $\calH$ and record exact synthesis trees in $\mathrm{retro}$.
  \item \textbf{end while}
\end{enumerate}
\textbf{Return} Scored history $\calH$ and 100\% valid synthesis trees $\mathrm{retro}$.
\end{algorithmbox}

\subsection*{Evaluation protocols, statistical analysis, docking and scaling}

All 22 non-degenerate PMO tasks (excluding \texttt{valsartan\_smarts}) were executed and scored in this study under a pinned PyTDC v1.1.14 and RDKit 2023.09.6 environment following the SynGA benchmark protocol~\cite{lo2026synga}. Hyperparameters were tuned on a stratified 11-task development split (seeds 0--2) and frozen without retuning across all 22 confirmation tasks on evaluation seeds 100--104 (Supplementary Note~1). Confirmation runs of \method, SynGBO and SynGA enforce zero duplicate oracle calls and 100\% template-valid synthesis routes verified by forward RDKit execution. All seven unconstrained baselines used seeds 100--104 at 10,000 calls (evaluating 100-call and 1,000-call prefixes directly): Graph GA, PMO-default GP BO, REINVENT, MolGA~\cite{tripp2023molga} (official PMO defaults with a 100-heavy-atom offspring cap matching ref.~\cite{tripp2024pitfalls} to prevent polymer memory blow-ups on size-unpenalized oracles), Genetic GFN~\cite{kim2024geneticgfn} (bundled ZINC RNN prior on GPU), modern GP BO (2024)~\cite{tripp2024pitfalls} (exact Tanimoto GP with MolGA acquisition optimization and 100-heavy-atom cap on GPU) and f-RAG~\cite{lee2024frag} (fragment-injection module trained for 8 epochs on preprocessed ZINC250K with the official PMO fragment vocabulary on GPU). PrexSyn and ReaSyn~v2 used seeds 100--102 and retained their native pretrained building-block and template vocabularies (223,243 blocks and 115 reactions for PrexSyn; ReaSyn~v2 was evaluated through 1,000 calls). Following standard PMO convention, if a baseline terminates early before the nominal budget, its final observed top-10 score is held constant to the budget ceiling when computing AUC and curves (Supplementary Note~2).

Reported standard deviations use the sample formula ($n - 1$ denominator). For aggregate PMO metrics over a task set (22 tasks in confirmation and 3 in catalogue scaling), we compute the per-task mean for each complete seed and report the mean $\pm$ sample s.d. across complete seeds on the $0$--$1$ scale (traditional $0$--$22$ sums appear in Supplementary Tables~\ref{stab:pertask_100}--\ref{stab:final_10k}). Pairwise comparisons use matched seed IDs available for both methods; two-sided 95\% Student $t$ confidence intervals and $p$-values are computed over the paired per-seed 22-task mean differences (four degrees of freedom for five-seed comparisons and two degrees of freedom for three-seed comparisons with PrexSyn; Supplementary Table~\ref{stab:pairwise}). These intervals quantify seed-to-seed variation on the fixed 22-task benchmark.

To compare retrieval strategies across all 22 confirmation tasks (seeds 100--104, 1,000 calls, 110 runs per arm, Extended Data Table~\ref{edtab:ablations}), we ran three matched-batch ($q = 10$) \method\ arms initialized from the exact same ten founder SMILES as SynGBO on every task--seed cell (330/330 runs with 100\% template-valid routes and zero duplicate calls): full \method\ ($q = 10$, GP-guided IVF), structural-analog IVF ($q = 10$, using structural analogues in place of the guided retrieval queries) and random compatible blocks ($q = 10$, replacing IVF lookup with uniform compatible block sampling).

Structure-based 3D docking transfer was evaluated across six LIT-PCBA~\cite{trannguyen2020litpcba} receptors (\texttt{ALDH1}, \texttt{ESR\_ant}, \texttt{TP53}, \texttt{ADRB2}, \texttt{MAPK1} and \texttt{PPARG}) on identical NVIDIA A40 GPUs using UniDock~\cite{yu2023unidock} ($n = 3$ seeds per receptor, 1,000 calls per run, 54 total runs, 100\% template-valid routes). Each candidate SMILES was converted to one 3D conformer with RDKit \texttt{srETKDGv3} (seed 1) and docked into a $22.5$\,\AA\ cubic box centered on the reference ligand using UniDock balanced search with Vina scoring (1 mode, energy range $3.0$, 3 refinement steps, seed 1). Following ref.~\cite{lo2026synga}, all three methods shared a 50-heavy-atom cap and maximized $0.5\,\mathrm{QED} + 0.05\max(-V, 0)$ (divided by $1.25$ and clipped to $[0, 1]$ for surrogate feedback; Fig.~\ref{fig:docking}a and Extended Data Table~\ref{edtab:docking} report the unscaled score). Across 54,000 evaluations, 82 entries (14 \method, 22 SynGBO and 46 SynGA) received zero Vina score from failed conformer or docking preparation while retaining their QED term. Diverse Vina score ranks ligands with negative Vina score by affinity, filters for $\mathrm{QED} > 0.5$ and greedily retains up to 100 compounds with pairwise RDKit path-fingerprint Tanimoto similarity $< 0.5$ (all 18 \method\ runs filled 100 slots; matching a common 77-hit cutoff across all runs yields $-9.74$, $-9.20$ and $-8.94$\,kcal/mol).

Catalogue-size scaling was benchmarked across four RDKit-validated, 91-template-matched libraries: commercial Enamine ($196{,}907$ blocks), an Enamine plus GDB-13s~\cite{buehler2023gdb13s} union ($598{,}872$ blocks) and $1{,}000{,}000$- and $2{,}000{,}000$-block libraries formed by streaming template-matched enumerated GDB-13s molecules onto Enamine. Runs covered three PMO tasks (\texttt{albuterol\_similarity}, \texttt{jnk3} and \texttt{scaffold\_hop}; $n = 3$ seeds, 1,000 calls) alongside a single-threaded CPU IVF query benchmark (200 random queries, warm lookup latency) and library loading / index construction timings. For multi-worker PMO and scaling comparisons, estimated concurrent worker RSS sums parent peak RSS plus worker count times maximum child peak RSS (SynGBO runs 4 outer / up to 9 worker processes); at two million blocks, cluster Slurm job-level peak RSS was also measured directly ($26.66$ versus $100.70$\,GiB). For CPU parallelization on the 196,907-block catalogue (Fig.~\ref{fig:pareto_scale}a and Extended Data Table~\ref{edtab:compute}), we combined single-core chemistry caching, compact 8-bit compatibility tables and a persistent copy-on-write worker pool (4 or 8 CPU workers) with deterministic per-worker random streams, reporting both the common concurrent RSS estimator ($7.46$ versus $39.16$\,GiB) and Slurm job-level physical memory ($3.90$\,GiB).

Chemical-space maps in Fig.~\ref{fig:chemistry} and Extended Data Fig.~\ref{edfig:tmap_properties} were built with TMAP2 v0.3.1~\cite{flores2026tmap2} over all 8,945 distinct canonical SMILES observed across 9,000 matched-seed evaluations (seeds 100--102, 1,000 calls) on \texttt{osimertinib\_mpo} for \method, SynGBO and ReaSyn~v2, embedding binary 2,048-bit radius-2 Morgan fingerprints with the Jaccard metric ($k = 20$ neighbours, 600 iterations, seed 42). Physicochemical summaries in Extended Data Table~\ref{edtab:physchem} compute heavy-atom count (HAC), molecular weight (MW), ring count, Wildman--Crippen $\mathrm{cLogP}$, QED, $\mathrm{Fsp}^3$, Ertl synthetic accessibility (SA) score and unique Bemis--Murcko scaffolds per top-10 in RDKit from saved evaluation ledgers (score ties broken lexicographically by canonical SMILES).

\section*{Data availability}
All benchmark tasks, pinned reaction templates and LIT-PCBA receptor structures are publicly accessible through PyTDC, LIT-PCBA, the RxnFlow prepared receptor archive and the SynGA benchmark release~\cite{gao2022pmo, trannguyen2020litpcba, seo2025rxnflow, lo2026synga}. Commercial Enamine building blocks require catalogue access from Enamine and can be extracted following the instructions in the repository README. The GDB-13s structures used in the computational catalogue-size stress tests are available from the Reymond group database collection~\cite{buehler2023gdb13s}. The machine-readable 22-task multi-budget benchmark table (\texttt{data/results/benchmark\_22task\_all\_methods.csv}), aggregated benchmark summary (\texttt{data/results/benchmark\_22task\_summary.json}) and campaign summary JSON (\texttt{data/results/paper\_summary.json}) are included in the public repository; full per-run evaluation traces, docking ledgers, ablation logs, completion manifests and figure-generation scripts will be deposited with a permanent archival DOI upon publication.

\section*{Code availability}
The \method\ Python package, together with test suites and reproduction scripts for \method, SynGA, SynGBO, development ablations, docking and catalogue scaling, is available at \url{https://github.com/afloresep/grove}. Upon publication, a tagged final release alongside the archived experiment runner and plotting scripts will be deposited with a permanent DOI.

\bibliographystyle{unsrtnat}
\bibliography{refs}

@article{flores2026tmap2,
  title={From Proteins and Molecules to Cats and Dogs: Visualization as Scalable Minimum Spanning Trees},
  author={Flores Sep{\'u}lveda, Alejandro and Boneschansker, Maarten and Probst, Daniel and Reymond, Jean-Louis},
  journal={ChemRxiv},
  year={2026},
  doi={10.26434/chemrxiv.15008307/v1},
  url={https://doi.org/10.26434/chemrxiv.15008307/v1},
  note={Preprint}
}

@article{buehler2023gdb13s,
  title={Molecular Framework Analysis of the Generated Database {GDB-13s}},
  author={Buehler, Ye and Reymond, Jean-Louis},
  journal={Journal of Chemical Information and Modeling},
  volume={63},
  number={2},
  pages={484--492},
  year={2023},
  doi={10.1021/acs.jcim.2c01107},
  url={https://doi.org/10.1021/acs.jcim.2c01107}
}

@inproceedings{lo2026synga,
  title={A Genetic Algorithm for Navigating Synthesizable Molecular Spaces},
  author={Lo, Alston and Coley, Connor W. and Matusik, Wojciech},
  booktitle={International Conference on Learning Representations (ICLR)},
  year={2026},
  note={arXiv:2509.20719v2}
}

@inproceedings{gao2022pmo,
  title={Sample Efficiency Matters: A Benchmark for Practical Molecular Optimization},
  author={Gao, Wenhao and Fu, Tianfan and Sun, Jimeng and Coley, Connor W.},
  booktitle={Advances in Neural Information Processing Systems (NeurIPS), Datasets and Benchmarks Track},
  year={2022},
  note={arXiv:2206.12411v2}
}

@inproceedings{gao2022synnet,
  title={Amortized Tree Generation for Bottom-up Synthesis Planning and Synthesizable Molecular Design},
  author={Gao, Wenhao and Mercado, Roc{\'\i}o and Coley, Connor W.},
  booktitle={International Conference on Learning Representations (ICLR)},
  year={2022},
  note={arXiv:2110.06389v2}
}

@inproceedings{luo2024chemprojector,
  title={Projecting Molecules into Synthesizable Chemical Spaces},
  author={Luo, Shitong and Gao, Wenhao and Wu, Zuofan and Peng, Jian and Coley, Connor W. and Ma, Jianzhu},
  booktitle={International Conference on Machine Learning (ICML)},
  year={2024},
  note={arXiv:2406.04628v2}
}

@article{gao2025synformer,
  title={Generative {AI} for Navigating Synthesizable Chemical Space},
  author={Gao, Wenhao and Luo, Shitong and Coley, Connor W.},
  journal={Proceedings of the National Academy of Sciences},
  volume={122},
  number={41},
  pages={e2415665122},
  year={2025},
  doi={10.1073/pnas.2415665122}
}

@article{luo2025prexsyn,
  title={Efficient and Programmable Exploration of Synthesizable Chemical Space},
  author={Luo, Shitong and Coley, Connor W.},
  journal={Transactions on Machine Learning Research (TMLR)},
  year={2026},
  note={arXiv:2512.00384v1}
}

@inproceedings{lee2026reasyn,
  title={Exploring Synthesizable Chemical Space with Iterative Pathway Refinements},
  author={Lee, Seul and Kreis, Karsten and Veccham, Srimukh Prasad and Liu, Meng and Reidenbach, Danny and Paliwal, Saee Gopal and Nie, Weili and Vahdat, Arash},
  booktitle={International Conference on Learning Representations (ICLR)},
  year={2026},
  note={Oral; arXiv:2509.16084v2}
}

@inproceedings{cretu2025synflownet,
  title={SynFlowNet: Design of Diverse and Novel Molecules with Synthesis Constraints},
  author={Cretu, Miruna and Harris, Charles and Igashov, Ilia and Schneuing, Arne and Segler, Marwin and Correia, Bruno and Roy, Julien and Bengio, Emmanuel and Li{\`o}, Pietro},
  booktitle={International Conference on Learning Representations (ICLR)},
  year={2025},
  note={arXiv:2405.01155v3}
}

@inproceedings{koziarski2024rgfn,
  title={RGFN: Synthesizable Molecular Generation Using GFlowNets},
  author={Koziarski, Micha{\l} and Rekesh, Andrei and Shevchuk, Dmytro and van der Sloot, Almer M. and Gai{\'n}ski, Piotr and Bengio, Yoshua and Liu, Cheng-Hao and Tyers, Mike and Batey, Robert A.},
  booktitle={Advances in Neural Information Processing Systems (NeurIPS)},
  year={2024},
  note={arXiv:2406.08506v2}
}

@inproceedings{seo2025rxnflow,
  title={Generative Flows on Synthetic Pathway for Drug Design},
  author={Seo, Seonghwan and Kim, Minsu and Shen, Tony and Ester, Martin and Park, Jinkyoo and Ahn, Sungsoo and Kim, Woo Youn},
  booktitle={International Conference on Learning Representations (ICLR)},
  year={2025},
  note={arXiv:2410.04542v2}
}

@article{swanson2024synthemol,
  title={Generative AI for Designing and Validating Easily Synthesizable and Structurally Novel Antibiotics},
  author={Swanson, Kyle and Liu, Gary and Catacutan, Denise B. and Arnold, Autumn and Zou, James Y. and Stokes, Jonathan M.},
  journal={Nature Machine Intelligence},
  volume={6},
  pages={338--353},
  year={2024}
}

@article{swanson2025synthemolrl,
  title={{SyntheMol-RL}: A Flexible Reinforcement Learning Framework for Designing Easily Synthesizable Antibiotics},
  author={Swanson, Kyle and Liu, Gary and Catacutan, Denise B. and McLellan, Stewart and Arnold, Autumn and Tu, Megan M. and Brown, Eric D. and Zou, James and Stokes, Jonathan M.},
  journal={Molecular Systems Biology},
  volume={22},
  pages={833--867},
  year={2026},
  doi={10.1038/s44320-026-00206-9}
}

@article{klarich2024thompson,
  title={Thompson Sampling---An Efficient Method for Searching Ultralarge Synthesis on Demand Databases},
  author={Klarich, Kathryn and Goldman, Brian and Kramer, Trevor and Riley, Patrick and Walters, W. Patrick},
  journal={Journal of Chemical Information and Modeling},
  volume={64},
  number={4},
  pages={1158--1171},
  year={2024}
}

@article{bemis1996frameworks,
  title={The Properties of Known Drugs. 1. Molecular Frameworks},
  author={Bemis, Guy W. and Murcko, Mark A.},
  journal={Journal of Medicinal Chemistry},
  volume={39},
  number={15},
  pages={2887--2893},
  year={1996},
  doi={10.1021/jm9602928}
}

@article{bemis1999sidechains,
  title={Properties of Known Drugs. 2. Side Chains},
  author={Bemis, Guy W. and Murcko, Mark A.},
  journal={Journal of Medicinal Chemistry},
  volume={42},
  number={25},
  pages={5095--5099},
  year={1999},
  doi={10.1021/jm9903996}
}

@article{rogers2010ecfp,
  title={Extended-Connectivity Fingerprints},
  author={Rogers, David and Hahn, Mathew},
  journal={Journal of Chemical Information and Modeling},
  volume={50},
  number={5},
  pages={742--754},
  year={2010},
  doi={10.1021/ci100050t}
}

@article{ralaivola2005graph,
  title={Graph Kernels for Chemical Informatics},
  author={Ralaivola, Liva and Swamidass, Sanjay J. and Saigo, Hiroto and Baldi, Pierre},
  journal={Neural Networks},
  volume={18},
  number={8},
  pages={1093--1110},
  year={2005},
  doi={10.1016/j.neunet.2005.07.009}
}

@article{tripp2024pitfalls,
  title={Diagnosing and Fixing Common Problems in Bayesian Optimization for Molecule Design},
  author={Tripp, Austin and Hern{\'a}ndez-Lobato, Jos{\'e} Miguel},
  journal={arXiv preprint arXiv:2406.07709v2},
  year={2024}
}

@inproceedings{balandat2019botorch,
  title={{BoTorch}: A Framework for Efficient {Monte-Carlo} {Bayesian} Optimization},
  author={Balandat, Maximilian and Karrer, Brian and Jiang, Daniel R. and Daulton, Samuel and Letham, Benjamin and Wilson, Andrew Gordon and Bakshy, Eytan},
  booktitle={Advances in Neural Information Processing Systems (NeurIPS)},
  volume={33},
  pages={21524--21538},
  year={2020}
}

@article{brown2019guacamol,
  title={GuacaMol: Benchmarking Models for De Novo Molecular Design},
  author={Brown, Nathan and Fiscato, Marco and Segler, Marwin H. S. and Vaucher, Alain C.},
  journal={Journal of Chemical Information and Modeling},
  volume={59},
  number={3},
  pages={1096--1108},
  year={2019}
}

@article{jensen2019graphga,
  title={A Graph-Based Genetic Algorithm and Generative Model/Monte Carlo Tree Search for the Exploration of Chemical Space},
  author={Jensen, Jan H.},
  journal={Chemical Science},
  volume={10},
  number={12},
  pages={3567--3572},
  year={2019}
}

@article{yu2023unidock,
  title={{Uni-Dock}: {GPU}-Accelerated Docking Enables Ultralarge Virtual Screening},
  author={Yu, Yuejiang and Cai, Chun and Wang, Jiayue and Bo, Zonghua and Zhu, Zhengdan and Zheng, Hang},
  journal={Journal of Chemical Theory and Computation},
  volume={19},
  number={11},
  pages={3336--3345},
  year={2023},
  doi={10.1021/acs.jctc.2c01145}
}

@article{trannguyen2020litpcba,
  title={{LIT-PCBA}: An Unbiased Data Set for Machine Learning and Virtual Screening},
  author={Tran-Nguyen, Viet-Khoa and Jacquemard, C{\'e}lien and Rognan, Didier},
  journal={Journal of Chemical Information and Modeling},
  volume={60},
  number={9},
  pages={4263--4273},
  year={2020},
  doi={10.1021/acs.jcim.0c00155}
}

@article{orsi2024map4c,
  title={One Chiral Fingerprint to Find Them All},
  author={Orsi, Markus and Reymond, Jean-Louis},
  journal={Journal of Cheminformatics},
  volume={16},
  pages={53},
  year={2024},
  doi={10.1186/s13321-024-00849-6}
}

@inproceedings{lee2024frag,
  title={Molecule Generation with Fragment Retrieval Augmentation},
  author={Lee, Seul and Kreis, Karsten and Veccham, Srimukh Prasad and Liu, Meng and Reidenbach, Danny and Peng, Yuxing and Paliwal, Saee and Nie, Weili and Vahdat, Arash},
  booktitle={Advances in Neural Information Processing Systems (NeurIPS)},
  year={2024},
  note={arXiv:2411.12078}
}

@inproceedings{kim2024geneticgfn,
  title={Genetic-guided {GFlowNets} for Sample Efficient Molecular Optimization},
  author={Kim, Hyeonah and Kim, Minsu and Choi, Sanghyeok and Park, Jinkyoo},
  booktitle={Advances in Neural Information Processing Systems (NeurIPS)},
  year={2024},
  note={arXiv:2402.05961}
}

@article{tripp2023molga,
  title={Genetic Algorithms Are Strong Baselines for Molecule Generation},
  author={Tripp, Austin and Hern{\'a}ndez-Lobato, Jos{\'e} Miguel},
  journal={arXiv preprint arXiv:2310.09267},
  year={2023}
}

@book{rasmussen2006gpml,
  author = {Rasmussen, Carl Edward and Williams, Christopher K. I.},
  title = {Gaussian Processes for Machine Learning},
  publisher = {MIT Press},
  year = {2006},
  address = {Cambridge, MA}
}

\section*{Acknowledgements}
Computations were performed on the UBELIX high-performance computing cluster at the University of Bern and on NVIDIA A40 GPUs for 3D protein docking.

\section*{Author contributions}
A.F.S. conceived the algorithm, implemented \method, designed and executed all computational experiments, analysed the results and wrote the manuscript. J.-L.R. supervised the project, guided chemical interpretation and edited the manuscript.

\section*{Competing interests}
The authors declare no competing interests.

\clearpage
\section*{Extended Data}

\setcounter{figure}{0}
\captionsetup[figure]{name=Extended Data Fig.,labelformat=nature}
\setcounter{table}{0}
\captionsetup[table]{name=Extended Data Table,labelformat=nature}

\begin{figure}[htbp]
\centering
\includegraphics[width=0.96\linewidth]{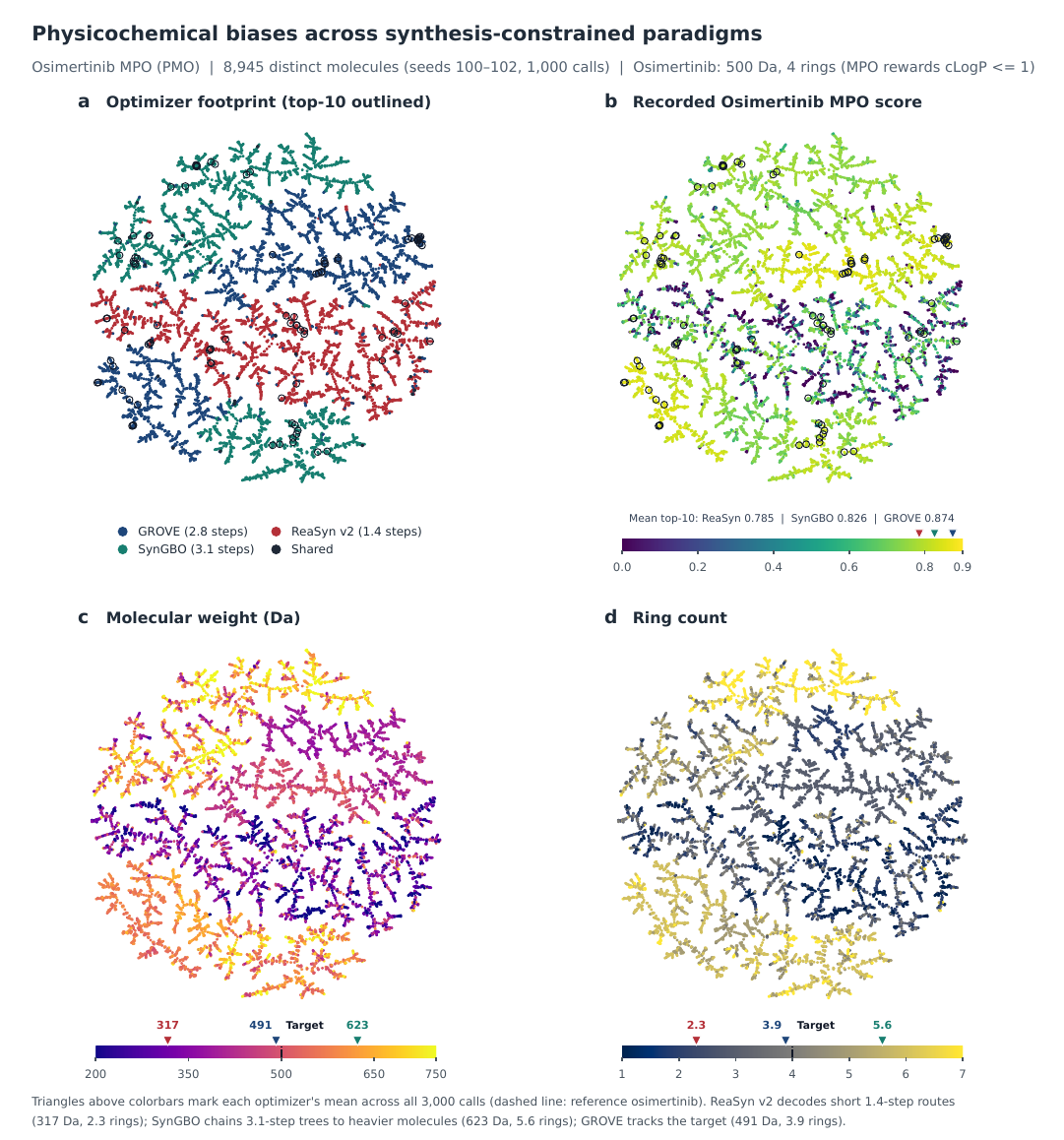}
\caption{\textbf{Physicochemical biases across synthesis-constrained paradigms on \texttt{osimertinib\_mpo}.} Shared TMAP2 minimum spanning tree over all 8,945 distinct molecules from 9,000 matched-seed evaluations (seeds 100--102, 1,000 calls per run) for \method, SynGBO and ReaSyn~v2, colored by \textbf{a}, optimizer footprint with mean route step count and each run's final top-10 molecules outlined in black, \textbf{b}, recorded \texttt{osimertinib\_mpo} score (clipped to $0$--$0.90$; triangles mark three-seed mean top-10 scores), \textbf{c}, molecular weight (Da, clipped to $200$--$750$\,Da) and \textbf{d}, ring count (clipped to $1$--$7$ rings). Triangles above colorbars mark means across all 3,000 evaluations and dashed lines mark reference osimertinib ($500$\,Da, $4$ rings). Full benchmark physicochemical summaries appear in Extended Data Table~\ref{edtab:physchem}.}
\label{edfig:tmap_properties}
\end{figure}

\begin{figure}[htbp]
\centering
\includegraphics[width=0.965\linewidth]{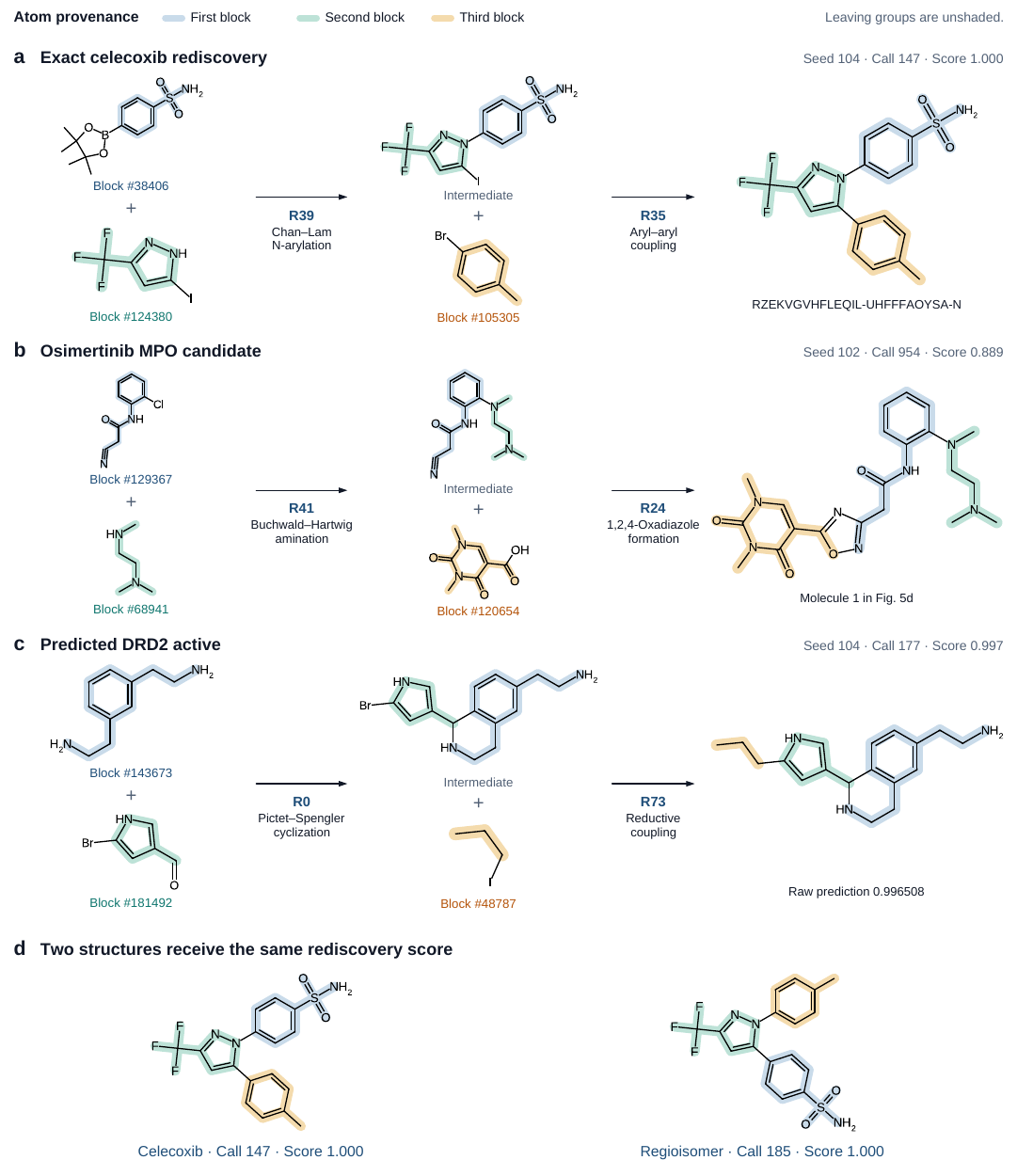}
\caption{\textbf{Two-step routes and a limitation of fingerprint-based rediscovery.} \textbf{a--c}, Forward execution of the reaction templates gives the recorded products. Blue, green and ochre mark atoms retained from the three Enamine blocks, labeled by catalogue index. \textbf{a}, Celecoxib from Chan--Lam $N$-arylation and aryl--aryl coupling with 4-bromotoluene. \textbf{b}, Molecule 1 in Fig.~\ref{fig:chemistry}d. \textbf{c}, A candidate scored by the DRD2 predictor. \textbf{d}, In seed 104 the aryl groups exchange positions on the pyrazole ring, yet the fingerprint oracle assigns both structures the maximum score.}
\label{edfig:chemistry_routes}
\end{figure}

\begin{table}[htbp]
\centering
\caption{\textbf{Structure-based 3D docking across six LIT-PCBA receptors.}}
\label{edtab:docking}
\resizebox{\linewidth}{!}{%
\begin{tabular}{@{}lcccccccc@{}}
\toprule
\textbf{Method} & \textbf{Calls} & \textbf{ALDH1} & \textbf{ESR\_ant} & \textbf{TP53} & \textbf{ADRB2} & \textbf{MAPK1} & \textbf{PPARG} & \textbf{Mean (6)} \\
\midrule
SynGA (paired) & 1,000 & $-9.74 \pm 0.21$ ($0.985$) & $-9.43 \pm 0.18$ ($0.952$) & $-6.83 \pm 0.11$ ($0.814$) & $-9.79 \pm 0.22$ ($0.976$) & $-8.19 \pm 0.12$ ($0.876$) & $-8.37 \pm 0.08$ ($0.888$) & $-8.73$ ($0.915$) \\
SynGBO (paired) & 1,000 & $-9.92 \pm 0.67$ ($1.015$) & $-9.69 \pm 0.64$ ($0.981$) & $-7.21 \pm 0.16$ ($0.876$) & $-10.22 \pm 0.24$ ($1.055$) & $-8.23 \pm 0.50$ ($0.903$) & $-8.65 \pm 0.40$ ($0.930$) & $-8.99$ ($0.960$) \\
\textbf{\method\ (paired)} & \textbf{1,000} & $\mathbf{-10.59} \pm 0.14$ ($\mathbf{1.076}$) & $\mathbf{-10.43} \pm 0.20$ ($\mathbf{1.027}$) & $\mathbf{-7.62} \pm 0.24$ ($\mathbf{0.908}$) & $\mathbf{-10.77} \pm 0.11$ ($\mathbf{1.079}$) & $\mathbf{-8.83} \pm 0.15$ ($\mathbf{0.943}$) & $\mathbf{-9.05} \pm 0.12$ ($\mathbf{0.962}$) & $\mathbf{-9.55}$ ($\mathbf{0.999}$) \\
\bottomrule
\end{tabular}%
}
\par\vspace{3pt}
\begin{minipage}{\linewidth}\footnotesize
Mean $\pm$ sample s.d. diverse Vina score (kcal/mol; more negative is stronger) across up to 100 diverse hits ($\mathrm{QED} > 0.5$, path Tanimoto $< 0.5$), with final top-10 docking-plus-QED score in parentheses ($n = 3$ seeds per target, 54 runs, 100\% template-valid routes, 50-heavy-atom cap, NVIDIA A40 GPUs~\cite{lo2026synga}). Median wall times: $85.5$\,min (\method), $102.5$\,min (SynGBO), $66.3$\,min (SynGA).
\end{minipage}
\end{table}

\begin{table}[htbp]
\centering
\caption{\textbf{Measured CPU runtime and memory for paired 1,000-call PMO runs and worker scaling.}}
\label{edtab:compute}
\resizebox{\linewidth}{!}{%
\begin{tabular}{@{}lccccc@{}}
\toprule
\textbf{Method / configuration} & \textbf{Runs} & \textbf{Wall time (min)} & \textbf{CPU time (min)} & \textbf{Est.\ RAM (GiB)} & \textbf{Physical RAM (GiB)} \\
\midrule
\multicolumn{6}{@{}l}{\textit{22-task, five-seed confirmation panel (196,907 Enamine blocks, CPU-only)}} \\
SynGBO (4 outer / up to 9 proc., CPU) & 110 & $30.1$ ($23.1$--$51.1$) & $93.4$ & $39.16$ & \nd \\
\method\ (1 worker, reference) & 110 & $106.5$ ($61.1$--$240.7$) & $105.6$ & $3.84$ & \nd \\
\textbf{\method\ (8 workers, CPU)} & \textbf{110} & $\mathbf{26.9}$ ($18.0$--$65.5$) & $\mathbf{68.6}$ & $\mathbf{7.46}$ & $\mathbf{3.90}$ \\
\midrule
\multicolumn{6}{@{}l}{\textit{Cluster CPU worker scaling sweep (5 tasks, seed 100, 1,000 calls)}} \\
\method\ (1 worker, CPU, cached) & 5 & $68.1$ ($58.9$--$85.3$) & $67.6$ & $1.79$ & $1.72$ \\
\method\ (4 workers, CPU) & 5 & $30.1$ ($24.3$--$40.1$) & $70.2$ & $4.61$ & $2.59$ \\
\method\ (8 workers, CPU) & 5 & $27.4$ ($23.2$--$37.0$) & $69.3$ & $7.32$ & $3.74$ \\
\bottomrule
\end{tabular}%
}
\par\vspace{3pt}
\begin{minipage}{\linewidth}\footnotesize
Top: 22-task, 1,000-call confirmation panel (8-worker \method\ achieves $0.655 \pm 0.013$ top-10 AUC vs.\ $0.669 \pm 0.016$ single-process and $0.571 \pm 0.008$ SynGBO). Bottom: five-task cluster CPU sweep. Wall time is median (min--max); CPU time is median; Est.\ RAM uses a common concurrent worker RSS estimator; Physical RAM is Slurm job max RSS / summed PSS (Methods).
\end{minipage}
\end{table}

\begin{table}[htbp]
\centering
\caption{\textbf{Computational catalogue-size stress test from 196,907 to 2,000,000 standardized blocks.}}
\label{edtab:scale}
\resizebox{\linewidth}{!}{%
\begin{tabular}{@{}rccccccccc@{}}
\toprule
\textbf{Blocks} & \textbf{Largest role} & \textbf{Load / IVF} & \textbf{Seed p50/p95} & \textbf{Role p50/p95} & \multicolumn{2}{c}{\textbf{3-task mean AUC (top-10)}} & \multicolumn{2}{c}{\textbf{Est.\ RAM (GiB)}} & \textbf{CPU min} \\
\cmidrule(lr){6-7}\cmidrule(lr){8-9}
& & \textbf{(s)} & \textbf{(ms)} & \textbf{(ms)} & \textbf{\method} & \textbf{SynGBO} & \textbf{\method} & \textbf{SynGBO} & \textbf{\method\ / GBO} \\
\midrule
196,907 & 70,440 & $8.9 / 0.6$ & $4.0 / 7.3$ & $1.8 / 3.4$ & $0.712$ ($0.784$) & $0.598$ ($0.764$) & $3.68$ & $35.16$ & $143.1 / 102.3$ \\
598,872 & 217,006 & $23.2 / 0.9$ & $6.4 / 8.7$ & $3.3 / 5.0$ & $0.710$ ($0.798$) & $0.591$ ($0.760$) & $8.87$ & $55.58$ & $167.0 / 100.4$ \\
1,000,000 & 408,656 & $37.5 / 201.0$ & $6.9 / 8.1$ & $5.6 / 7.5$ & $0.707$ ($0.797$) & $0.544$ ($0.674$) & $14.00$ & $105.76$ & $166.3 / 129.9$ \\
2,000,000 & 1,038,115 & $93.9 / 459.1$ & $5.8 / 7.4$ & $5.8 / 7.1$ & $0.686$ ($0.780$) & $0.556$ ($0.720$) & $26.83$ & $196.38$ & $163.1 / 121.8$ \\
\bottomrule
\end{tabular}%
}
\par\vspace{3pt}
\begin{minipage}{\linewidth}\footnotesize
Enamine ($196{,}907$) augmented with 91-template-matched GDB-13s molecules~\cite{buehler2023gdb13s}. IVF latency: warm single-core CPU median/p95 across 200 queries. Optimizer metrics: 3-task mean (\texttt{albuterol\_similarity}, \texttt{jnk3}, \texttt{scaffold\_hop}; $n = 3$ seeds, 1,000 calls). At 2M blocks, Slurm job peak RSS was $26.66$ vs.\ $100.70$\,GiB ($3.78\times$ lower), and median wall time was $165.3$ vs.\ $38.1$\,min.
\end{minipage}
\end{table}

\begin{table}[htbp]
\centering
\caption{\textbf{Reagent retrieval at a fixed batch size and reference configurations across all 22 PMO tasks at 1,000 calls.}}
\label{edtab:ablations}
\resizebox{\linewidth}{!}{%
\begin{tabular}{@{}lcccccc@{}}
\toprule
\textbf{Variant} & \textbf{Runs} & \textbf{100-call top-10} & \textbf{1k top-10 score} & \textbf{1k top-10 AUC} & \textbf{$\Delta$ AUC} & \textbf{Wall (min)} \\
\midrule
\method\ (default $q = 1, 2$, single process) & 110/110 & $\mathbf{0.561} \pm 0.030$ & $\mathbf{0.760} \pm 0.017$ & $\mathbf{0.669} \pm 0.016$ & $+0.011$ & $106.5$ \\
\method\ (default $q = 1, 2$, 8 workers) & 110/110 & \nd & \nd & $0.655 \pm 0.013$ & \nd & $26.9^{a}$ \\
\textbf{\method\ ($q = 10$, GP-dual IVF)} & \textbf{110/110} & $0.524 \pm 0.018$ & $0.754 \pm 0.020$ & $0.658 \pm 0.014$ & \nd & $26.0$ \\
Structural-analog IVF ($q = 10$) & 110/110 & $0.494 \pm 0.023$ & $0.725 \pm 0.015$ & $0.627 \pm 0.011$ & $-0.030^{\dagger}$ & $26.7$ \\
No IVF guidance ($q = 10$, random compatible blocks) & 110/110 & $0.478 \pm 0.021$ & $0.675 \pm 0.014$ & $0.588 \pm 0.008$ & $-0.070^{\dagger}$ & $27.2$ \\
SynGBO ($q = 10$, baseline) & 110/110 & $0.449 \pm 0.014$ & $0.701 \pm 0.022$ & $0.571 \pm 0.008$ & $-0.087^{\dagger}$ & $30.1^{a}$ \\
\bottomrule
\end{tabular}%
}
\par\vspace{3pt}
\begin{minipage}{\linewidth}\footnotesize
22-task confirmation means $\pm$ sample s.d. across five seeds (100--104, 100\% template-valid routes); $\Delta$ AUC is relative to \method\ ($q = 10$; selected paired comparisons in Supplementary Table~\ref{stab:pairwise}). $^{\dagger}$Paired five-seed 95\% $t$-CI excludes zero. $^{a}$Multi-worker wall time; other \method\ rows are single-process. Dashes indicate omitted or inapplicable values.
\end{minipage}
\end{table}

\begin{table}[htbp]
\centering
\caption{\textbf{Physicochemical, synthetic-accessibility and scaffold-diversity profiles at 1,000 calls.}}
\label{edtab:physchem}
\resizebox{\linewidth}{!}{%
\begin{tabular}{@{}lccccccccccc@{}}
\toprule
& & \multicolumn{8}{c}{\textbf{Top-10 molecules (mean)}} & \multicolumn{2}{c}{\textbf{All calls (mean)}} \\
\cmidrule(lr){3-10}\cmidrule(lr){11-12}
\textbf{Method / regime} & $N_{\mathrm{top10}}$ & \textbf{HAC} & \textbf{MW (Da)} & \textbf{Rings} & \textbf{cLogP} & \textbf{QED} & \textbf{Fsp\textsuperscript{3}} & \textbf{SA} & \textbf{Scaf./10} & \textbf{MW (Da)} & \textbf{Rings} \\
\midrule
\multicolumn{12}{@{}l}{\textit{22-task PMO benchmark at 1,000 calls (unconstrained vs.\ synthesis-constrained)}} \\
Graph GA (uncon.) & $1{,}100$ & $26.36$ & $375.1$ & $3.33$ & $3.09$ & $0.56$ & $0.34$ & $3.41$ & $7.98$ & $314.1$ & $2.65$ \\
GP BO-PMO (uncon.) & $1{,}100$ & $26.41$ & $375.1$ & $3.45$ & $2.94$ & $0.57$ & $0.32$ & $3.34$ & $7.64$ & $377.0$ & $3.31$ \\
REINVENT (uncon.) & $1{,}100$ & $24.72$ & $350.8$ & $3.00$ & $3.04$ & $0.66$ & $0.32$ & $2.72$ & $8.83$ & $330.1$ & $2.66$ \\
MolGA (uncon.) & $1{,}100$ & $35.44$ & $514.1$ & $4.47$ & $4.15$ & $0.44$ & $0.38$ & $4.38$ & $6.25$ & $454.6$ & $3.95$ \\
Genetic GFN (uncon.) & $1{,}100$ & $26.18$ & $369.6$ & $3.04$ & $3.16$ & $0.60$ & $0.35$ & $2.96$ & $5.63$ & $334.7$ & $2.69$ \\
GP BO (2024) (uncon.) & $1{,}100$ & $36.31$ & $526.2$ & $4.32$ & $3.98$ & $0.43$ & $0.40$ & $4.26$ & $3.35$ & $518.1$ & $4.27$ \\
f-RAG (uncon.) & $1{,}100$ & $30.58$ & $430.0$ & $4.05$ & $3.50$ & $0.50$ & $0.35$ & $3.70$ & $7.35$ & $435.3$ & $3.88$ \\
SynGA (routes) & $1{,}100$ & $33.87$ & $487.8$ & $3.97$ & $4.23$ & $0.45$ & $0.39$ & $3.44$ & $7.71$ & $516.8$ & $4.23$ \\
SynGBO (routes) & $1{,}100$ & $35.53$ & $505.1$ & $4.34$ & $4.40$ & $0.46$ & $0.39$ & $3.53$ & $5.77$ & $531.3$ & $4.48$ \\
PrexSyn (routes) & $660$ & $32.03$ & $464.5$ & $4.28$ & $3.87$ & $0.46$ & $0.40$ & $3.85$ & $9.38$ & $486.2$ & $4.34$ \\
ReaSyn v2 (routes) & $660$ & $25.99$ & $369.3$ & $3.20$ & $3.30$ & $0.59$ & $0.33$ & $2.83$ & $7.92$ & $302.2$ & $2.45$ \\
\textbf{\method\ (ours)} & $\mathbf{1{,}100}$ & $35.61$ & $512.3$ & $4.36$ & $4.46$ & $0.43$ & $0.42$ & $3.79$ & $5.43$ & $533.7$ & $4.40$ \\
\midrule
\multicolumn{12}{@{}l}{\textit{Six-target LIT-PCBA docking at 1,000 calls (top-10 by docking-plus-QED score; mean Vina in parentheses)}} \\
SynGA ($-9.47$\,kcal/mol) & $180$ & $24.61$ & $341.3$ & $3.82$ & $3.35$ & $0.88$ & $0.43$ & $3.44$ & $9.67$ & $423.6$ & $3.98$ \\
SynGBO ($-10.22$\,kcal/mol) & $180$ & $25.37$ & $343.8$ & $4.18$ & $3.51$ & $0.90$ & $0.44$ & $3.17$ & $8.89$ & $354.7$ & $3.76$ \\
\textbf{\method} ($-10.89$\,kcal/mol) & $\mathbf{180}$ & $25.28$ & $340.4$ & $4.28$ & $3.56$ & $0.91$ & $0.40$ & $3.44$ & $9.61$ & $343.5$ & $3.85$ \\
\midrule
\multicolumn{12}{@{}l}{\textit{Six-target LIT-PCBA docking at 1,000 calls (unfiltered top-10 Vina ignoring QED)}} \\
SynGA ($-11.21$\,kcal/mol) & $180$ & $38.95$ & $540.8$ & $6.19$ & $5.85$ & $0.35$ & $0.33$ & $3.75$ & $9.78$ & \nd & \nd \\
SynGBO ($-10.67$\,kcal/mol) & $180$ & $29.26$ & $398.6$ & $4.89$ & $4.20$ & $0.75$ & $0.45$ & $3.55$ & $9.17$ & \nd & \nd \\
\textbf{\method} ($-11.04$\,kcal/mol) & $\mathbf{180}$ & $27.10$ & $368.5$ & $4.52$ & $3.89$ & $0.84$ & $0.40$ & $3.49$ & $9.11$ & \nd & \nd \\
\bottomrule
\end{tabular}%
}
\par\vspace{3pt}
\begin{minipage}{\linewidth}\footnotesize
Grand means across per-run top-10 molecules ($1{,}100$ for five-seed PMO, $660$ for three-seed PrexSyn/ReaSyn~v2 and $180$ for three-seed docking) and across all 1,000 calls per run. SA is Ertl synthetic accessibility score (lower is easier); Scaf./10 is mean unique Bemis--Murcko scaffolds per top-10 set.
\end{minipage}
\end{table}

\clearpage
\section*{Supplementary Information}

\setcounter{table}{0}
\captionsetup[table]{name=Supplementary Table,labelformat=nature}

\subsection*{Supplementary Note 1 \textbar\ Development and held-out task results}

{\raggedright Architectural hyperparameters were tuned on a stratified 11-task development split (\texttt{albuterol\_similarity}, \texttt{celecoxib\_rediscovery}, \texttt{drd2}, \texttt{isomers\_c7h8n2o2}, \texttt{jnk3}, \texttt{median1}, \texttt{osimertinib\_mpo}, \texttt{qed}, \texttt{ranolazine\_mpo}, \texttt{scaffold\_hop} and \texttt{sitagliptin\_mpo}; seeds 0 to 2), leaving the remaining 11 tasks (\texttt{amlodipine\_mpo}, \texttt{deco\_hop}, \texttt{fexofenadine\_mpo}, \texttt{gsk3b}, \texttt{isomers\_c9h10n2o2pf2cl}, \texttt{median2}, \texttt{mestranol\_similarity}, \texttt{perindopril\_mpo}, \texttt{thiothixene\_rediscovery}, \texttt{troglitazone\_rediscovery} and \texttt{zaleplon\_mpo}) untouched during tuning. The frozen configuration was evaluated on all 22 tasks using evaluation seeds 100 to 104.\par}

Across seeds 100 to 104, \method\ outperforms SynGBO on both halves on the $0$--$1$ per-task mean scale. At 100 calls, \method\ leads SynGBO by $+0.100$ final top-10 score ($0.515 \pm 0.027$ versus $0.415 \pm 0.016$) on the held-out half, compared with $+0.124$ ($0.606 \pm 0.043$ versus $0.483 \pm 0.037$) on the development half.

At 1,000 calls, \method\ leads SynGBO by $+0.102$ top-10 AUC ($0.629 \pm 0.020$ versus $0.527 \pm 0.017$) and $+0.067$ final top-10 score ($0.715 \pm 0.024$ versus $0.648 \pm 0.033$) on the held-out half, exceeding the $+0.093$ top-10 AUC ($0.708 \pm 0.012$ versus $0.615 \pm 0.026$) and $+0.050$ final score ($0.804 \pm 0.014$ versus $0.754 \pm 0.015$) gains on the development half. At 10,000 calls, \method\ leads SynGBO by $+0.050$ top-10 AUC ($0.750 \pm 0.014$ versus $0.701 \pm 0.017$) and $+0.039$ final score ($0.778 \pm 0.016$ versus $0.739 \pm 0.019$) on the held-out half, versus $+0.021$ top-10 AUC ($0.811 \pm 0.010$ versus $0.791 \pm 0.003$) and $+0.015$ final score ($0.837 \pm 0.012$ versus $0.822 \pm 0.003$) on the development half.

\subsection*{Supplementary Note 2 \textbar\ Score computation and run protocol}

All empirical comparisons come from runs executed in this study under PyTDC v1.1.14 and RDKit 2023.09.6. PMO metrics are computed from saved per-molecule trajectories using a 100-call trapezoidal grid anchored at $\bar{y}_{10}(0) = 0$ (Methods), holding the final observed top-10 score constant to the nominal budget after any early stop. Because \texttt{deco\_hop} and \texttt{scaffold\_hop} share mutable module state in PyTDC v1.1.14, multi-task PrexSyn runs on \texttt{deco\_hop} were isolated in dedicated single-task oracle processes. SynGA scores complete final batches; reported metrics truncate each trajectory strictly to its first 1,000 or 10,000 evaluations in recorded order.

\subsection*{Supplementary Note 3 \textbar\ Gaussian process fitting and reagent ranking}

\textbf{Parameter estimation.} We minimize the negative log marginal likelihood plus independent quadratic penalties on the five parameters below. For training scores $y$, let $m$ denote their mean clipped to $[0,1]$ and $v$ their population variance clipped to $[0.0025,0.25]$. Each penalty is half the squared deviation from its center in units of the indicated standard deviation.

\begin{center}
\small
\begin{tabular}{@{}llccc@{}}
\toprule
Parameter & Symbol & Center & Standard deviation & Bounds \\
\midrule
Constant mean & $\mu_0$ & $m$ & $0.25$ & $[0,1]$ \\
Log signal variance & $\log\sigma_f^2$ & $\log v$ & $2.0$ & $[\log(10^{-4}),0]$ \\
Log noise variance & $\log\sigma_n^2$ & $\log(0.001)$ & $1.5$ & $[\log(10^{-5}),\log(0.05)]$ \\
Descriptor weight & $w$ & $0.12$ & $0.18$ & $[0,0.40]$ \\
Log length scale & $\log\ell$ & $0$ & $1.25$ & $[\log(0.25),\log(6)]$ \\
\bottomrule
\end{tabular}
\end{center}

We initialize the first three parameters at their penalty centers and run L-BFGS-B from four $(w,\ell)$ pairs: $(0.02,1)$, $(0.12,1)$, $(0.25,0.8)$ and $(0.38,1.5)$. We retain the lowest finite objective after at most 40 iterations per start with relative function tolerance $10^{-9}$.

\textbf{Variance floor.} Let $n$ be the total number of evaluated products, $y_{\max}$ the highest score and $\Delta y$ the difference between the highest and lowest scores in the full history. We set the signal variance to the larger of the fitted variance and the following floor,
\begin{equation}
\tag{S1}\label{eq:varfloor}
\sigma_{\min}^2 =
\begin{cases}
0.25 & \text{if } n\le100 \ \text{or } y_{\max}<0.50 \ \text{or } \Delta y<0.15,\\
\max\!\left(0.25\exp\!\left[-(n-100)/150\right],0.05\right) & \text{otherwise}.
\end{cases}
\end{equation}
We then clip the fitted noise variance to $[10^{-5},0.05\sigma_f^2]$. These adjustments apply before computing both the predictive and retrieval weights. We add $10^{-9}$ to the diagonal of the joint predictive covariance before drawing batch samples.

\textbf{Ranking compatible blocks.} Let $L(x)=\|c(x)\|_1$ be the total fingerprint count and $L_E$ its median among the top $\min(8,\max(1,\lfloor n_{\mathrm{tr}}/4\rfloor))$ products in the training set of size $n_{\mathrm{tr}}$. The same products supply the fallback direction in Eq.~\ref{eq:ivf}. If their mean unit vector has norm at most $10^{-12}$, we normalize an all-ones vector instead.

For a unit query $u$ and target count $L^\star$, a block $b$ scores $u_b^\top u-\lambda |L(b)-L^\star|/\max(L^\star,8)$. For growth we target $L_E$ minus the intermediate count, clipped to $[6,\max(L_E,24)]$. For guided replacement of a leaf with count $L_b$ in a product with count $L_p$, we target $L_b+L_E-L_p$ clipped to $[4,\max(1.5L_b,L_E)]$. Both use $\lambda=0.20$. Structural analogues target $L_b$ with $\lambda=0.35$.

\textbf{Single-block products.} Each active round also retrieves up to 24 blocks per query across the full catalogue. One query uses $d_{\mathrm{GP}}$ with target $L_E$ and $\lambda=0.25$. Four queries mix each of the four best observed unit fingerprints with $d_{\mathrm{GP}}$ in proportions $0.85$ and $0.15$, targeting the corresponding product count with $\lambda=0.30$. Three more mix a random unit block vector and $d_{\mathrm{GP}}$ equally, targeting 12, 20 and 30 counts with $\lambda=0.45$. We normalize each mixture before lookup. The separate containment timing in Fig.~\ref{fig:pareto_scale}b uses $\tilde c(b)^\top v/(\|\tilde c(b)\|_2^2+0.25\|v\|_2^2)$ for a query vector $v$.

\begin{table}[htbp]
\centering
\caption{\textbf{Paired statistical comparisons across all 22 PMO tasks.}}
\label{stab:pairwise}
\resizebox{\linewidth}{!}{%
\begin{tabular}{@{}llccccc@{}}
\toprule
\textbf{Regime / metric} & \textbf{Comparison} & \textbf{Seeds} & \textbf{$\Delta$ mean (0--1)} & \textbf{95\% paired $t$-CI} & \textbf{Two-sided $p$} & \textbf{Tasks won} \\
\midrule
\multicolumn{7}{@{}l}{\textit{100 oracle calls (top-10 score)}} \\
100-call top-10 & \method\ vs.\ GP BO (2024) & 5 & $+0.016$ & $[-0.022, +0.053]$ & \nd & 15/22 \\
100-call top-10 & \method\ vs.\ f-RAG & 5 & $+0.047$ & $[+0.007, +0.088]$ & $0.030$ & 15/22 \\
100-call top-10 & \method\ vs.\ SynGBO & 5 & $+0.112$ & $[+0.061, +0.163]$ & \nd & 22/22 \\
\midrule
\multicolumn{7}{@{}l}{\textit{1,000 oracle calls (top-10 AUC and final top-10 score)}} \\
1k top-10 AUC & \method\ vs.\ GP BO (2024) & 5 & $+0.015$ & $[-0.004, +0.034]$ & \nd & 15/22 \\
1k final top-10 & \method\ vs.\ GP BO (2024) & 5 & $-0.004$ & $[-0.032, +0.024]$ & \nd & 12/22 \\
1k top-10 AUC & \method\ vs.\ f-RAG & 5 & $+0.090$ & $[+0.071, +0.109]$ & $2.0 \times 10^{-4}$ & 18/22 \\
1k top-10 AUC & \method\ vs.\ SynGBO & 5 & $+0.098$ & $[+0.070, +0.125]$ & \nd & 22/22 \\
1k final top-10 & \method\ vs.\ SynGBO & 5 & $+0.059$ & $[+0.027, +0.090]$ & \nd & 18/22 \\
1k top-10 AUC & \method\ vs.\ MolGA & 5 & $+0.147$ & $[+0.122, +0.172]$ & \nd & 21/22 \\
1k top-10 AUC & \method\ vs.\ Genetic GFN & 5 & $+0.184$ & $[+0.160, +0.209]$ & \nd & 22/22 \\
\midrule
\multicolumn{7}{@{}l}{\textit{10,000 oracle calls (top-10 AUC and final top-10 score)}} \\
10k top-10 AUC & \method\ vs.\ GP BO (2024) & 5 & $+0.026$ & $[+0.003, +0.050]$ & $0.037$ & 16/22 \\
10k final top-10 & \method\ vs.\ GP BO (2024) & 5 & $+0.042$ & $[+0.015, +0.069]$ & $0.013$ & 17/22 \\
10k top-10 AUC & \method\ vs.\ SynGBO & 5 & $+0.035$ & $[+0.018, +0.052]$ & $0.0046$ & 18/22 \\
10k final top-10 & \method\ vs.\ SynGBO & 5 & $+0.027$ & $[+0.005, +0.049]$ & $0.027$ & \nd \\
10k top-10 AUC & \method\ vs.\ f-RAG & 5 & $+0.051$ & $[+0.041, +0.060]$ & $1.3 \times 10^{-4}$ & 17/22 \\
10k final top-10 & \method\ vs.\ f-RAG & 5 & $+0.026$ & $[+0.012, +0.041]$ & $0.0078$ & \nd \\
10k top-10 AUC & \method\ vs.\ PrexSyn & 3 & $+0.055$ & $[+0.014, +0.096]$ & \nd & 21/22 \\
10k final top-10 & \method\ vs.\ PrexSyn & 3 & $-0.006$ & $[-0.056, +0.043]$ & \nd & \nd \\
10k top-10 AUC & \method\ vs.\ Genetic GFN & 5 & $+0.062$ & $[+0.044, +0.080]$ & \nd & 19/22 \\
10k final top-10 & \method\ vs.\ Genetic GFN & 5 & $+0.009$ & $[-0.006, +0.025]$ & \nd & \nd \\
10k top-10 AUC & \method\ vs.\ MolGA & 5 & $+0.081$ & $[+0.072, +0.089]$ & \nd & 20/22 \\
10k final top-10 & \method\ vs.\ MolGA & 5 & $+0.050$ & $[+0.040, +0.060]$ & \nd & \nd \\
\midrule
\multicolumn{7}{@{}l}{\textit{22-task matched-batch ($q = 10$) retrieval comparisons (1,000 calls)}} \\
1k top-10 AUC & \method\ ($q=10$) vs.\ SynGBO & 5 & $+0.087$ & $[+0.061, +0.113]$ & \nd & \nd \\
100-call top-10 & \method\ ($q=10$) vs.\ SynGBO & 5 & $+0.075$ & $[+0.047, +0.104]$ & \nd & \nd \\
1k top-10 AUC & Analog IVF vs.\ Random blocks & 5 & $+0.040$ & $[+0.033, +0.046]$ & \nd & \nd \\
1k final top-10 & Analog IVF vs.\ Random blocks & 5 & $+0.050$ & $[+0.025, +0.075]$ & \nd & \nd \\
100-call top-10 & GP-dual IVF vs.\ Analog IVF & 5 & $+0.030$ & $[+0.016, +0.044]$ & $0.0041$ & \nd \\
1k top-10 AUC & GP-dual IVF vs.\ Analog IVF & 5 & $+0.030$ & $[+0.003, +0.057]$ & $0.035$ & \nd \\
1k top-10 AUC & \method\ ($q=1,2$) vs.\ \method\ ($q=10$) & 5 & $+0.011$ & $[-0.014, +0.036]$ & \nd & \nd \\
100-call top-10 & \method\ ($q=1,2$) vs.\ \method\ ($q=10$) & 5 & $+0.037$ & $[-0.009, +0.082]$ & \nd & \nd \\
\bottomrule
\end{tabular}%
}
\par\vspace{3pt}
\begin{minipage}{\linewidth}\footnotesize
Paired two-sided 95\% Student $t$ intervals over per-seed 22-task mean differences (4 d.f.\ for five-seed comparisons on seeds 100--104; 2 d.f.\ for three-seed comparisons on seeds 100--102).
\end{minipage}
\end{table}

\begin{landscape}
\begin{table}[p]
\centering
\caption{\textbf{Complete 22-task PMO benchmark across all twelve evaluated optimizers at 100 oracle calls.}}
\label{stab:pertask_100}
\resizebox{\linewidth}{!}{%
\begin{tabular}{@{}llccccccc@{\hspace{10pt}}ccccc@{}}
\toprule
& & \multicolumn{7}{c}{\textbf{Unconstrained (no synthesis routes)}} & \multicolumn{5}{c}{\textbf{Synthesis-constrained (explicit routes)}} \\
\cmidrule(lr){3-9}\cmidrule(lr){10-14}
\textbf{PMO task} & \textbf{Type} & \textbf{Graph GA} & \textbf{GP BO (PMO)} & \textbf{REINVENT} & \textbf{MolGA} & \textbf{Genetic GFN} & \textbf{GP BO (2024)} & \textbf{f-RAG} & \textbf{SynGA} & \textbf{SynGBO} & \textbf{PrexSyn} & \textbf{ReaSyn v2} & \textbf{\method} \\
\midrule
Albuterol sim. & Simil. & $0.368 \pm 0.022$ & $0.371 \pm 0.007$ & $0.375 \pm 0.023$ & $0.358 \pm 0.011$ & $0.363 \pm 0.014$ & $0.625 \pm 0.101$ & $0.644 \pm 0.059$ & $0.327 \pm 0.012$ & $0.439 \pm 0.068$ & $0.308 \pm 0.025$ & $0.387 \pm 0.027$ & $\mathbf{0.725} \pm 0.112$ \\
Amlodipine MPO & MPO & $0.454 \pm 0.010$ & $0.454 \pm 0.017$ & $0.448 \pm 0.011$ & $0.451 \pm 0.008$ & $0.450 \pm 0.008$ & $0.502 \pm 0.016$ & $\mathbf{0.556} \pm 0.010$ & $0.420 \pm 0.018$ & $0.472 \pm 0.016$ & $0.390 \pm 0.024$ & $0.449 \pm 0.011$ & $0.500 \pm 0.034$ \\
Celecoxib redisc. & Redisc. & $0.251 \pm 0.011$ & $0.246 \pm 0.015$ & $0.251 \pm 0.013$ & $0.257 \pm 0.009$ & $0.242 \pm 0.007$ & $0.576 \pm 0.028$ & $0.393 \pm 0.019$ & $0.243 \pm 0.013$ & $0.384 \pm 0.027$ & $0.193 \pm 0.008$ & $0.251 \pm 0.010$ & $\mathbf{0.716} \pm 0.069$ \\
Deco hop & Hop & $0.560 \pm 0.005$ & $0.561 \pm 0.006$ & $0.562 \pm 0.007$ & $0.558 \pm 0.004$ & $0.561 \pm 0.006$ & $0.570 \pm 0.018$ & $\mathbf{0.600} \pm 0.004$ & $0.581 \pm 0.002$ & $0.582 \pm 0.004$ & $0.558 \pm 0.005$ & $0.559 \pm 0.005$ & $0.586 \pm 0.005$ \\
DRD2 & Bioact. & $0.074 \pm 0.034$ & $0.071 \pm 0.038$ & $0.053 \pm 0.032$ & $0.071 \pm 0.037$ & $0.054 \pm 0.041$ & $0.666 \pm 0.395$ & $\mathbf{0.923} \pm 0.017$ & $0.107 \pm 0.067$ & $0.572 \pm 0.390$ & $0.114 \pm 0.026$ & $0.134 \pm 0.065$ & $0.673 \pm 0.383$ \\
Fexofenadine MPO & MPO & $0.588 \pm 0.019$ & $0.570 \pm 0.019$ & $0.573 \pm 0.009$ & $0.573 \pm 0.018$ & $0.567 \pm 0.024$ & $0.687 \pm 0.032$ & $0.693 \pm 0.004$ & $0.606 \pm 0.013$ & $0.642 \pm 0.035$ & $0.611 \pm 0.016$ & $0.585 \pm 0.027$ & $\mathbf{0.700} \pm 0.035$ \\
GSK3$\beta$ & Bioact. & $0.140 \pm 0.013$ & $0.131 \pm 0.023$ & $0.140 \pm 0.026$ & $0.121 \pm 0.022$ & $0.115 \pm 0.019$ & $0.606 \pm 0.091$ & $\mathbf{0.716} \pm 0.026$ & $0.317 \pm 0.015$ & $0.622 \pm 0.083$ & $0.240 \pm 0.010$ & $0.133 \pm 0.013$ & $0.666 \pm 0.121$ \\
Isomers C7H8N2O2 & Isomer & $0.028 \pm 0.025$ & $0.023 \pm 0.020$ & $0.062 \pm 0.043$ & $0.016 \pm 0.020$ & $0.077 \pm 0.037$ & $\mathbf{0.817} \pm 0.087$ & $0.541 \pm 0.078$ & $0.004 \pm 0.005$ & $0.538 \pm 0.097$ & $0.217 \pm 0.076$ & $0.182 \pm 0.101$ & $0.684 \pm 0.083$ \\
Isomers C9H10... & Isomer & $0.168 \pm 0.074$ & $0.196 \pm 0.053$ & $0.254 \pm 0.081$ & $0.127 \pm 0.074$ & $0.260 \pm 0.068$ & $\mathbf{0.732} \pm 0.083$ & $0.455 \pm 0.041$ & $0.061 \pm 0.028$ & $0.407 \pm 0.078$ & $0.214 \pm 0.056$ & $0.252 \pm 0.050$ & $0.648 \pm 0.067$ \\
JNK3 & Bioact. & $0.078 \pm 0.022$ & $0.063 \pm 0.012$ & $0.080 \pm 0.005$ & $0.080 \pm 0.014$ & $0.068 \pm 0.012$ & $0.429 \pm 0.064$ & $\mathbf{0.572} \pm 0.042$ & $0.161 \pm 0.014$ & $0.333 \pm 0.059$ & $0.107 \pm 0.006$ & $0.084 \pm 0.015$ & $0.518 \pm 0.087$ \\
Median 1 & Simil. & $0.131 \pm 0.005$ & $0.134 \pm 0.004$ & $0.139 \pm 0.009$ & $0.137 \pm 0.012$ & $0.138 \pm 0.006$ & $\mathbf{0.385} \pm 0.021$ & $0.251 \pm 0.005$ & $0.104 \pm 0.006$ & $0.207 \pm 0.016$ & $0.114 \pm 0.006$ & $0.133 \pm 0.007$ & $0.324 \pm 0.012$ \\
Median 2 & Simil. & $0.154 \pm 0.006$ & $0.150 \pm 0.005$ & $0.145 \pm 0.006$ & $0.153 \pm 0.007$ & $0.148 \pm 0.003$ & $\mathbf{0.277} \pm 0.018$ & $0.213 \pm 0.006$ & $0.148 \pm 0.003$ & $0.184 \pm 0.006$ & $0.140 \pm 0.004$ & $0.150 \pm 0.001$ & $0.274 \pm 0.034$ \\
Mestranol sim. & Simil. & $0.286 \pm 0.016$ & $0.281 \pm 0.016$ & $0.274 \pm 0.023$ & $0.283 \pm 0.017$ & $0.279 \pm 0.021$ & $0.456 \pm 0.074$ & $0.466 \pm 0.014$ & $0.241 \pm 0.014$ & $0.333 \pm 0.049$ & $0.238 \pm 0.001$ & $0.286 \pm 0.009$ & $\mathbf{0.469} \pm 0.062$ \\
Osimertinib MPO & MPO & $0.650 \pm 0.028$ & $0.652 \pm 0.033$ & $0.645 \pm 0.039$ & $0.656 \pm 0.016$ & $0.642 \pm 0.034$ & $0.760 \pm 0.016$ & $\mathbf{0.793} \pm 0.006$ & $0.609 \pm 0.020$ & $0.749 \pm 0.031$ & $0.680 \pm 0.030$ & $0.644 \pm 0.053$ & $0.769 \pm 0.034$ \\
Perindopril MPO & MPO & $0.372 \pm 0.013$ & $0.375 \pm 0.008$ & $0.361 \pm 0.017$ & $0.370 \pm 0.020$ & $0.366 \pm 0.011$ & $0.461 \pm 0.030$ & $0.477 \pm 0.017$ & $0.370 \pm 0.031$ & $0.435 \pm 0.031$ & $0.357 \pm 0.003$ & $0.365 \pm 0.007$ & $\mathbf{0.477} \pm 0.025$ \\
QED & Prop. & $0.910 \pm 0.005$ & $0.908 \pm 0.010$ & $0.911 \pm 0.009$ & $0.898 \pm 0.012$ & $0.912 \pm 0.007$ & $\mathbf{0.937} \pm 0.005$ & $0.892 \pm 0.013$ & $0.820 \pm 0.025$ & $0.877 \pm 0.049$ & $0.801 \pm 0.007$ & $0.907 \pm 0.009$ & $0.931 \pm 0.013$ \\
Ranolazine MPO & MPO & $0.204 \pm 0.027$ & $0.236 \pm 0.014$ & $0.261 \pm 0.023$ & $0.201 \pm 0.026$ & $0.240 \pm 0.032$ & $0.723 \pm 0.039$ & $0.623 \pm 0.009$ & $0.646 \pm 0.013$ & $0.719 \pm 0.043$ & $0.562 \pm 0.037$ & $0.269 \pm 0.046$ & $\mathbf{0.733} \pm 0.033$ \\
Scaffold hop & Hop & $0.425 \pm 0.009$ & $0.424 \pm 0.010$ & $0.430 \pm 0.010$ & $0.421 \pm 0.006$ & $0.425 \pm 0.009$ & $0.442 \pm 0.033$ & $\mathbf{0.481} \pm 0.004$ & $0.458 \pm 0.003$ & $0.461 \pm 0.011$ & $0.425 \pm 0.006$ & $0.423 \pm 0.008$ & $0.477 \pm 0.010$ \\
Sitagliptin MPO & MPO & $0.113 \pm 0.026$ & $0.083 \pm 0.023$ & $0.119 \pm 0.033$ & $0.091 \pm 0.022$ & $0.112 \pm 0.031$ & $\mathbf{0.195} \pm 0.071$ & $0.091 \pm 0.014$ & $0.041 \pm 0.018$ & $0.028 \pm 0.028$ & $0.022 \pm 0.002$ & $0.098 \pm 0.026$ & $0.118 \pm 0.133$ \\
Thiothixene redisc. & Redisc. & $0.245 \pm 0.008$ & $0.240 \pm 0.009$ & $0.241 \pm 0.013$ & $0.244 \pm 0.011$ & $0.237 \pm 0.013$ & $0.428 \pm 0.055$ & $0.346 \pm 0.016$ & $0.218 \pm 0.010$ & $0.322 \pm 0.029$ & $0.207 \pm 0.004$ & $0.239 \pm 0.006$ & $\mathbf{0.577} \pm 0.064$ \\
Troglitazone redisc. & Redisc. & $0.198 \pm 0.010$ & $0.197 \pm 0.004$ & $0.197 \pm 0.005$ & $0.190 \pm 0.008$ & $0.195 \pm 0.005$ & $0.339 \pm 0.024$ & $0.264 \pm 0.004$ & $0.192 \pm 0.007$ & $0.250 \pm 0.014$ & $0.175 \pm 0.007$ & $0.191 \pm 0.008$ & $\mathbf{0.342} \pm 0.038$ \\
Zaleplon MPO & MPO & $0.308 \pm 0.028$ & $0.300 \pm 0.029$ & $0.319 \pm 0.032$ & $0.310 \pm 0.043$ & $0.297 \pm 0.055$ & $0.380 \pm 0.069$ & $0.302 \pm 0.021$ & $0.221 \pm 0.043$ & $0.317 \pm 0.042$ & $0.145 \pm 0.028$ & $0.313 \pm 0.041$ & $\mathbf{0.429} \pm 0.116$ \\
\midrule
\textbf{Mean $\pm$ s.d.} & 0--1 & $0.305 \pm 0.003$ & $0.303 \pm 0.003$ & $0.311 \pm 0.005$ & $0.298 \pm 0.003$ & $0.307 \pm 0.004$ & $0.545 \pm 0.010$ & $0.513 \pm 0.005$ & $0.313 \pm 0.006$ & $0.449 \pm 0.014$ & $0.310 \pm 0.006$ & $0.320 \pm 0.007$ & $\mathbf{0.561 \pm 0.030}$ \\
\textbf{Sum (0--22)} & PMO & $6.707$ & $6.666$ & $6.839$ & $6.566$ & $6.747$ & $11.993$ & $11.292$ & $6.896$ & $9.875$ & $6.820$ & $7.034$ & $\mathbf{12.337}$ \\
\textbf{Mean rank} & 1--12 & $7.32$ & $8.36$ & $7.45$ & $8.68$ & $8.59$ & $2.41$ & $2.95$ & $8.86$ & $4.41$ & $9.50$ & $7.77$ & $\mathbf{1.68}$ \\
\textbf{Tasks won (/22)} & Top-10 & $0$ & $0$ & $0$ & $0$ & $0$ & $6$ & $7$ & $0$ & $0$ & $0$ & $0$ & $\mathbf{9}$ \\
\bottomrule
\end{tabular}%
}
\par\vspace{4pt}
\begin{minipage}{\linewidth}\footnotesize
Per-task top-10 score at 100 oracle calls (mean $\pm$ sample s.d., $0$--$1$ scale; Methods) across all 22 PMO tasks under PyTDC v1.1.14 / RDKit 2023.09.6. Five seeds (100--104) for all methods except PrexSyn and ReaSyn~v2 (three seeds, 100--102). Bold marks the highest row mean.
\end{minipage}
\end{table}
\end{landscape}

\begin{landscape}
\begin{table}[p]
\centering
\caption{\textbf{Top-10 AUC across 22 PMO tasks at 1,000 oracle calls.}}
\label{stab:pertask_1k}
\setlength{\tabcolsep}{3pt}
\resizebox{\linewidth}{!}{%
\begin{tabular}{@{}llccccccc@{\hspace{10pt}}ccccc@{}}
\toprule
& & \multicolumn{7}{c}{\textbf{Unconstrained (no synthesis routes)}} & \multicolumn{5}{c}{\textbf{Synthesis-constrained (explicit routes)}} \\
\cmidrule(lr){3-9}\cmidrule(lr){10-14}
\textbf{PMO task} & \textbf{Type} & \textbf{Graph GA} & \textbf{GP BO (PMO)} & \textbf{REINVENT} & \textbf{MolGA} & \textbf{Genetic GFN} & \textbf{GP BO (2024)} & \textbf{f-RAG} & \textbf{SynGA} & \textbf{SynGBO} & \textbf{PrexSyn} & \textbf{ReaSyn v2} & \textbf{\method} \\
\midrule
Albuterol sim. & Simil. & $0.443 \pm 0.024$ & $0.551 \pm 0.040$ & $0.433 \pm 0.023$ & $0.578 \pm 0.044$ & $0.559 \pm 0.036$ & $0.824 \pm 0.068$ & $0.764 \pm 0.051$ & $0.445 \pm 0.033$ & $0.678 \pm 0.022$ & $0.383 \pm 0.015$ & $0.487 \pm 0.038$ & $\mathbf{0.903} \pm 0.032$ \\
Amlodipine MPO & MPO & $0.470 \pm 0.022$ & $0.469 \pm 0.005$ & $0.457 \pm 0.011$ & $0.517 \pm 0.026$ & $0.517 \pm 0.024$ & $0.591 \pm 0.032$ & $0.583 \pm 0.019$ & $0.473 \pm 0.012$ & $0.548 \pm 0.044$ & $0.430 \pm 0.005$ & $0.457 \pm 0.009$ & $\mathbf{0.599} \pm 0.018$ \\
Celecoxib redisc. & Redisc. & $0.335 \pm 0.034$ & $0.386 \pm 0.038$ & $0.319 \pm 0.011$ & $0.435 \pm 0.019$ & $0.427 \pm 0.035$ & $0.778 \pm 0.038$ & $0.469 \pm 0.018$ & $0.322 \pm 0.010$ & $0.593 \pm 0.027$ & $0.265 \pm 0.014$ & $0.357 \pm 0.020$ & $\mathbf{0.808} \pm 0.034$ \\
Deco hop & Hop & $0.550 \pm 0.005$ & $0.557 \pm 0.007$ & $0.546 \pm 0.004$ & $0.570 \pm 0.009$ & $0.565 \pm 0.009$ & $0.584 \pm 0.046$ & $\mathbf{0.714} \pm 0.057$ & $0.578 \pm 0.002$ & $0.574 \pm 0.012$ & $0.550 \pm 0.004$ & $0.548 \pm 0.003$ & $0.675 \pm 0.089$ \\
DRD2 & Bioact. & $0.704 \pm 0.038$ & $0.474 \pm 0.213$ & $0.529 \pm 0.066$ & $0.828 \pm 0.017$ & $0.664 \pm 0.106$ & $0.769 \pm 0.336$ & $\mathbf{0.936} \pm 0.003$ & $0.773 \pm 0.046$ & $0.778 \pm 0.283$ & $0.339 \pm 0.035$ & $0.770 \pm 0.027$ & $0.897 \pm 0.054$ \\
Fexofenadine MPO & MPO & $0.633 \pm 0.012$ & $0.600 \pm 0.017$ & $0.613 \pm 0.008$ & $0.694 \pm 0.032$ & $0.645 \pm 0.017$ & $\mathbf{0.751} \pm 0.028$ & $0.710 \pm 0.008$ & $0.658 \pm 0.017$ & $0.686 \pm 0.019$ & $0.625 \pm 0.003$ & $0.631 \pm 0.009$ & $0.746 \pm 0.033$ \\
GSK3$\beta$ & Bioact. & $0.397 \pm 0.059$ & $0.479 \pm 0.067$ & $0.392 \pm 0.057$ & $0.610 \pm 0.061$ & $0.531 \pm 0.055$ & $0.761 \pm 0.041$ & $\mathbf{0.827} \pm 0.016$ & $0.567 \pm 0.075$ & $0.762 \pm 0.051$ & $0.414 \pm 0.061$ & $0.376 \pm 0.011$ & $0.800 \pm 0.045$ \\
Isomers C7H8N2O2 & Isomer & $0.672 \pm 0.030$ & $0.393 \pm 0.072$ & $0.492 \pm 0.103$ & $0.727 \pm 0.047$ & $0.718 \pm 0.057$ & $\mathbf{0.900} \pm 0.037$ & $0.741 \pm 0.026$ & $0.437 \pm 0.078$ & $0.796 \pm 0.022$ & $0.576 \pm 0.068$ & $0.720 \pm 0.010$ & $0.885 \pm 0.042$ \\
Isomers C9H10... & Isomer & $0.546 \pm 0.070$ & $0.463 \pm 0.061$ & $0.514 \pm 0.031$ & $0.619 \pm 0.072$ & $0.658 \pm 0.016$ & $\mathbf{0.811} \pm 0.073$ & $0.633 \pm 0.046$ & $0.441 \pm 0.056$ & $0.634 \pm 0.067$ & $0.426 \pm 0.017$ & $0.527 \pm 0.031$ & $0.741 \pm 0.084$ \\
JNK3 & Bioact. & $0.194 \pm 0.026$ & $0.189 \pm 0.027$ & $0.224 \pm 0.070$ & $0.384 \pm 0.033$ & $0.243 \pm 0.116$ & $0.630 \pm 0.055$ & $\mathbf{0.703} \pm 0.017$ & $0.394 \pm 0.100$ & $0.606 \pm 0.058$ & $0.181 \pm 0.011$ & $0.269 \pm 0.075$ & $0.680 \pm 0.058$ \\
Median 1 & Simil. & $0.178 \pm 0.005$ & $0.220 \pm 0.010$ & $0.187 \pm 0.013$ & $0.259 \pm 0.008$ & $0.230 \pm 0.010$ & $\mathbf{0.389} \pm 0.003$ & $0.287 \pm 0.010$ & $0.168 \pm 0.009$ & $0.280 \pm 0.009$ & $0.154 \pm 0.003$ & $0.180 \pm 0.011$ & $0.332 \pm 0.002$ \\
Median 2 & Simil. & $0.176 \pm 0.017$ & $0.201 \pm 0.022$ & $0.163 \pm 0.003$ & $0.201 \pm 0.029$ & $0.186 \pm 0.007$ & $\mathbf{0.359} \pm 0.011$ & $0.240 \pm 0.011$ & $0.175 \pm 0.010$ & $0.257 \pm 0.014$ & $0.152 \pm 0.001$ & $0.172 \pm 0.006$ & $0.313 \pm 0.003$ \\
Mestranol sim. & Simil. & $0.363 \pm 0.029$ & $0.417 \pm 0.017$ & $0.325 \pm 0.019$ & $0.435 \pm 0.015$ & $0.394 \pm 0.024$ & $0.692 \pm 0.081$ & $0.506 \pm 0.018$ & $0.329 \pm 0.018$ & $0.483 \pm 0.039$ & $0.300 \pm 0.008$ & $0.322 \pm 0.012$ & $\mathbf{0.802} \pm 0.113$ \\
Osimertinib MPO & MPO & $0.720 \pm 0.005$ & $0.703 \pm 0.019$ & $0.715 \pm 0.006$ & $0.754 \pm 0.010$ & $0.743 \pm 0.008$ & $0.764 \pm 0.011$ & $0.778 \pm 0.004$ & $0.734 \pm 0.006$ & $0.745 \pm 0.024$ & $0.711 \pm 0.009$ & $0.713 \pm 0.013$ & $\mathbf{0.795} \pm 0.017$ \\
Perindopril MPO & MPO & $0.399 \pm 0.014$ & $0.404 \pm 0.019$ & $0.375 \pm 0.011$ & $0.462 \pm 0.021$ & $0.431 \pm 0.017$ & $0.545 \pm 0.031$ & $0.515 \pm 0.009$ & $0.454 \pm 0.016$ & $0.528 \pm 0.071$ & $0.397 \pm 0.003$ & $0.406 \pm 0.015$ & $\mathbf{0.588} \pm 0.048$ \\
QED & Prop. & $0.880 \pm 0.005$ & $0.879 \pm 0.005$ & $0.887 \pm 0.002$ & $0.887 \pm 0.004$ & $0.893 \pm 0.001$ & $0.896 \pm 0.004$ & $0.881 \pm 0.003$ & $0.867 \pm 0.006$ & $0.881 \pm 0.015$ & $0.831 \pm 0.005$ & $0.882 \pm 0.003$ & $\mathbf{0.897} \pm 0.003$ \\
Ranolazine MPO & MPO & $0.512 \pm 0.023$ & $0.499 \pm 0.030$ & $0.483 \pm 0.032$ & $0.665 \pm 0.019$ & $0.579 \pm 0.040$ & $0.745 \pm 0.022$ & $0.667 \pm 0.014$ & $0.701 \pm 0.011$ & $0.726 \pm 0.012$ & $0.630 \pm 0.008$ & $0.554 \pm 0.041$ & $\mathbf{0.757} \pm 0.009$ \\
Scaffold hop & Hop & $0.430 \pm 0.005$ & $0.444 \pm 0.009$ & $0.428 \pm 0.006$ & $0.467 \pm 0.010$ & $0.454 \pm 0.005$ & $0.507 \pm 0.100$ & $0.480 \pm 0.006$ & $0.473 \pm 0.007$ & $0.472 \pm 0.007$ & $0.433 \pm 0.002$ & $0.431 \pm 0.013$ & $\mathbf{0.514} \pm 0.018$ \\
Sitagliptin MPO & MPO & $0.231 \pm 0.022$ & $0.187 \pm 0.031$ & $0.213 \pm 0.025$ & $0.349 \pm 0.069$ & $0.214 \pm 0.023$ & $\mathbf{0.445} \pm 0.071$ & $0.226 \pm 0.048$ & $0.166 \pm 0.024$ & $0.212 \pm 0.055$ & $0.125 \pm 0.009$ & $0.229 \pm 0.006$ & $0.322 \pm 0.142$ \\
Thiothixene redisc. & Redisc. & $0.274 \pm 0.010$ & $0.301 \pm 0.027$ & $0.278 \pm 0.021$ & $0.359 \pm 0.048$ & $0.343 \pm 0.020$ & $0.599 \pm 0.022$ & $0.394 \pm 0.018$ & $0.294 \pm 0.022$ & $0.488 \pm 0.030$ & $0.252 \pm 0.016$ & $0.278 \pm 0.006$ & $\mathbf{0.623} \pm 0.008$ \\
Troglitazone redisc. & Redisc. & $0.226 \pm 0.007$ & $0.259 \pm 0.008$ & $0.219 \pm 0.005$ & $0.272 \pm 0.030$ & $0.256 \pm 0.009$ & $\mathbf{0.612} \pm 0.104$ & $0.298 \pm 0.009$ & $0.250 \pm 0.022$ & $0.410 \pm 0.017$ & $0.206 \pm 0.001$ & $0.232 \pm 0.009$ & $0.520 \pm 0.014$ \\
Zaleplon MPO & MPO & $0.372 \pm 0.016$ & $0.369 \pm 0.019$ & $0.399 \pm 0.009$ & $0.397 \pm 0.022$ & $0.401 \pm 0.013$ & $0.429 \pm 0.017$ & $0.375 \pm 0.005$ & $0.339 \pm 0.027$ & $0.424 \pm 0.051$ & $0.249 \pm 0.026$ & $0.376 \pm 0.015$ & $\mathbf{0.510} \pm 0.031$ \\
\midrule
\textbf{Mean $\pm$ s.d.} & 0--1 & $0.441 \pm 0.001$ & $0.429 \pm 0.021$ & $0.418 \pm 0.007$ & $0.521 \pm 0.006$ & $0.484 \pm 0.006$ & $0.654 \pm 0.008$ & $0.579 \pm 0.002$ & $0.456 \pm 0.011$ & $0.571 \pm 0.008$ & $0.392 \pm 0.007$ & $0.451 \pm 0.006$ & $\mathbf{0.669 \pm 0.016}$ \\
\textbf{Sum (0--22)} & PMO & $9.705$ & $9.442$ & $9.190$ & $11.469$ & $10.652$ & $14.382$ & $12.727$ & $10.039$ & $12.561$ & $8.629$ & $9.918$ & $\mathbf{14.707}$ \\
\textbf{Mean rank (AUC)} & 1--12 & $8.86$ & $8.95$ & $9.86$ & $4.95$ & $6.36$ & $2.14$ & $3.64$ & $7.86$ & $4.14$ & $11.09$ & $8.59$ & $\mathbf{1.55}$ \\
\textbf{Tasks won (/22)} & AUC & $0$ & $0$ & $0$ & $0$ & $0$ & $7$ & $4$ & $0$ & $0$ & $0$ & $0$ & $\mathbf{11}$ \\
\bottomrule
\end{tabular}%
}
\par\vspace{4pt}
\begin{minipage}{\linewidth}\footnotesize
Per-task means $\pm$ sample s.d. across five seeds (100--104) except for PrexSyn and ReaSyn v2 (100--102). Bold marks the highest mean per row. 
\end{minipage}
\end{table}
\end{landscape}

\begin{landscape}
\begin{table}[p]
\centering
\caption{\textbf{Final top-10 score across 22 PMO tasks at 1,000 oracle calls.}}
\label{stab:final_1k}
\setlength{\tabcolsep}{3pt}
\resizebox{\linewidth}{!}{%
\begin{tabular}{@{}llccccccc@{\hspace{10pt}}ccccc@{}}
\toprule
& & \multicolumn{7}{c}{\textbf{Unconstrained (no synthesis routes)}} & \multicolumn{5}{c}{\textbf{Synthesis-constrained (explicit routes)}} \\
\cmidrule(lr){3-9}\cmidrule(lr){10-14}
\textbf{PMO task} & \textbf{Type} & \textbf{Graph GA} & \textbf{GP BO (PMO)} & \textbf{REINVENT} & \textbf{MolGA} & \textbf{Genetic GFN} & \textbf{GP BO (2024)} & \textbf{f-RAG} & \textbf{SynGA} & \textbf{SynGBO} & \textbf{PrexSyn} & \textbf{ReaSyn v2} & \textbf{\method} \\
\midrule
Albuterol sim. & Simil. & $0.571 \pm 0.026$ & $0.691 \pm 0.053$ & $0.536 \pm 0.034$ & $0.730 \pm 0.086$ & $0.774 \pm 0.036$ & $0.978 \pm 0.050$ & $0.898 \pm 0.045$ & $0.544 \pm 0.032$ & $0.884 \pm 0.069$ & $0.584 \pm 0.019$ & $0.633 \pm 0.054$ & $\mathbf{1.000} \pm 0.000$ \\
Amlodipine MPO & MPO & $0.523 \pm 0.031$ & $0.518 \pm 0.012$ & $0.500 \pm 0.015$ & $0.590 \pm 0.036$ & $0.592 \pm 0.028$ & $\mathbf{0.702} \pm 0.054$ & $0.652 \pm 0.033$ & $0.528 \pm 0.010$ & $0.700 \pm 0.119$ & $0.498 \pm 0.016$ & $0.517 \pm 0.012$ & $0.692 \pm 0.009$ \\
Celecoxib redisc. & Redisc. & $0.451 \pm 0.045$ & $0.474 \pm 0.056$ & $0.408 \pm 0.032$ & $0.517 \pm 0.019$ & $0.575 \pm 0.057$ & $\mathbf{0.895} \pm 0.000$ & $0.549 \pm 0.036$ & $0.374 \pm 0.006$ & $0.856 \pm 0.055$ & $0.424 \pm 0.036$ & $0.472 \pm 0.010$ & $0.891 \pm 0.009$ \\
Deco hop & Hop & $0.593 \pm 0.006$ & $0.598 \pm 0.013$ & $0.585 \pm 0.003$ & $0.612 \pm 0.010$ & $0.610 \pm 0.010$ & $0.672 \pm 0.122$ & $\mathbf{0.871} \pm 0.016$ & $0.620 \pm 0.004$ & $0.667 \pm 0.104$ & $0.603 \pm 0.004$ & $0.591 \pm 0.005$ & $0.754 \pm 0.115$ \\
DRD2 & Bioact. & $0.974 \pm 0.024$ & $0.738 \pm 0.341$ & $0.986 \pm 0.007$ & $0.998 \pm 0.002$ & $0.983 \pm 0.037$ & $0.993 \pm 0.012$ & $\mathbf{0.999} \pm 0.001$ & $0.986 \pm 0.006$ & $0.999 \pm 0.002$ & $0.873 \pm 0.058$ & $0.988 \pm 0.008$ & $0.991 \pm 0.004$ \\
Fexofenadine MPO & MPO & $0.709 \pm 0.017$ & $0.652 \pm 0.021$ & $0.676 \pm 0.013$ & $0.790 \pm 0.043$ & $0.729 \pm 0.021$ & $\mathbf{0.847} \pm 0.029$ & $0.783 \pm 0.006$ & $0.741 \pm 0.017$ & $0.778 \pm 0.039$ & $0.710 \pm 0.008$ & $0.708 \pm 0.014$ & $0.831 \pm 0.021$ \\
GSK3$\beta$ & Bioact. & $0.539 \pm 0.084$ & $0.679 \pm 0.118$ & $0.671 \pm 0.125$ & $0.764 \pm 0.063$ & $0.821 \pm 0.079$ & $0.889 \pm 0.022$ & $\mathbf{0.950} \pm 0.017$ & $0.708 \pm 0.107$ & $0.894 \pm 0.034$ & $0.708 \pm 0.082$ & $0.563 \pm 0.042$ & $0.909 \pm 0.020$ \\
Isomers C7H8N2O2 & Isomer & $0.872 \pm 0.034$ & $0.651 \pm 0.108$ & $0.876 \pm 0.077$ & $0.920 \pm 0.059$ & $0.931 \pm 0.030$ & $\mathbf{0.995} \pm 0.011$ & $0.888 \pm 0.017$ & $0.677 \pm 0.045$ & $0.937 \pm 0.033$ & $0.847 \pm 0.029$ & $0.938 \pm 0.059$ & $0.992 \pm 0.017$ \\
Isomers C9H10... & Isomer & $0.683 \pm 0.088$ & $0.642 \pm 0.061$ & $0.694 \pm 0.025$ & $0.800 \pm 0.082$ & $0.850 \pm 0.016$ & $\mathbf{0.900} \pm 0.045$ & $0.768 \pm 0.032$ & $0.631 \pm 0.086$ & $0.780 \pm 0.067$ & $0.631 \pm 0.034$ & $0.675 \pm 0.049$ & $0.822 \pm 0.083$ \\
JNK3 & Bioact. & $0.291 \pm 0.054$ & $0.274 \pm 0.052$ & $0.454 \pm 0.196$ & $0.522 \pm 0.071$ & $0.401 \pm 0.232$ & $0.758 \pm 0.064$ & $0.822 \pm 0.024$ & $0.552 \pm 0.133$ & $\mathbf{0.838} \pm 0.054$ & $0.350 \pm 0.033$ & $0.514 \pm 0.178$ & $0.798 \pm 0.100$ \\
Median 1 & Simil. & $0.223 \pm 0.009$ & $0.274 \pm 0.016$ & $0.244 \pm 0.021$ & $0.313 \pm 0.013$ & $0.317 \pm 0.025$ & $\mathbf{0.419} \pm 0.000$ & $0.324 \pm 0.014$ & $0.201 \pm 0.010$ & $0.357 \pm 0.003$ & $0.238 \pm 0.005$ & $0.241 \pm 0.011$ & $0.357 \pm 0.002$ \\
Median 2 & Simil. & $0.217 \pm 0.029$ & $0.240 \pm 0.037$ & $0.194 \pm 0.006$ & $0.236 \pm 0.036$ & $0.226 \pm 0.018$ & $\mathbf{0.407} \pm 0.012$ & $0.282 \pm 0.017$ & $0.201 \pm 0.014$ & $0.332 \pm 0.012$ & $0.184 \pm 0.007$ & $0.218 \pm 0.011$ & $0.351 \pm 0.005$ \\
Mestranol sim. & Simil. & $0.447 \pm 0.044$ & $0.517 \pm 0.024$ & $0.391 \pm 0.023$ & $0.554 \pm 0.026$ & $0.515 \pm 0.061$ & $0.934 \pm 0.095$ & $0.569 \pm 0.024$ & $0.398 \pm 0.023$ & $0.624 \pm 0.068$ & $0.417 \pm 0.017$ & $0.394 \pm 0.016$ & $\mathbf{0.944} \pm 0.124$ \\
Osimertinib MPO & MPO & $0.789 \pm 0.007$ & $0.767 \pm 0.034$ & $0.783 \pm 0.008$ & $0.829 \pm 0.011$ & $0.824 \pm 0.011$ & $0.831 \pm 0.010$ & $0.836 \pm 0.007$ & $0.813 \pm 0.012$ & $0.821 \pm 0.020$ & $0.793 \pm 0.011$ & $0.785 \pm 0.010$ & $\mathbf{0.873} \pm 0.008$ \\
Perindopril MPO & MPO & $0.443 \pm 0.018$ & $0.446 \pm 0.031$ & $0.415 \pm 0.013$ & $0.532 \pm 0.034$ & $0.503 \pm 0.021$ & $0.656 \pm 0.062$ & $0.576 \pm 0.009$ & $0.513 \pm 0.022$ & $0.656 \pm 0.098$ & $0.476 \pm 0.002$ & $0.477 \pm 0.026$ & $\mathbf{0.718} \pm 0.069$ \\
QED & Prop. & $0.936 \pm 0.005$ & $0.931 \pm 0.008$ & $0.942 \pm 0.002$ & $0.945 \pm 0.002$ & $0.946 \pm 0.001$ & $0.947 \pm 0.002$ & $0.939 \pm 0.003$ & $0.938 \pm 0.004$ & $0.943 \pm 0.005$ & $0.934 \pm 0.006$ & $0.940 \pm 0.002$ & $\mathbf{0.948} \pm 0.001$ \\
Ranolazine MPO & MPO & $0.645 \pm 0.033$ & $0.666 \pm 0.048$ & $0.646 \pm 0.047$ & $0.797 \pm 0.020$ & $0.734 \pm 0.056$ & $0.812 \pm 0.019$ & $0.752 \pm 0.015$ & $0.770 \pm 0.008$ & $0.799 \pm 0.015$ & $0.742 \pm 0.007$ & $0.678 \pm 0.031$ & $\mathbf{0.822} \pm 0.016$ \\
Scaffold hop & Hop & $0.473 \pm 0.001$ & $0.488 \pm 0.012$ & $0.466 \pm 0.007$ & $0.521 \pm 0.028$ & $0.500 \pm 0.008$ & $0.582 \pm 0.140$ & $0.528 \pm 0.013$ & $0.515 \pm 0.006$ & $0.523 \pm 0.007$ & $0.490 \pm 0.005$ & $0.480 \pm 0.021$ & $\mathbf{0.593} \pm 0.047$ \\
Sitagliptin MPO & MPO & $0.315 \pm 0.045$ & $0.243 \pm 0.050$ & $0.296 \pm 0.047$ & $0.528 \pm 0.100$ & $0.289 \pm 0.023$ & $0.566 \pm 0.101$ & $0.333 \pm 0.065$ & $0.248 \pm 0.030$ & $0.336 \pm 0.064$ & $0.251 \pm 0.030$ & $0.307 \pm 0.026$ & $\mathbf{0.578} \pm 0.082$ \\
Thiothixene redisc. & Redisc. & $0.329 \pm 0.023$ & $0.355 \pm 0.037$ & $0.332 \pm 0.025$ & $0.434 \pm 0.054$ & $0.433 \pm 0.016$ & $\mathbf{0.694} \pm 0.030$ & $0.459 \pm 0.030$ & $0.349 \pm 0.028$ & $0.634 \pm 0.020$ & $0.386 \pm 0.071$ & $0.353 \pm 0.013$ & $0.668 \pm 0.000$ \\
Troglitazone redisc. & Redisc. & $0.281 \pm 0.013$ & $0.307 \pm 0.014$ & $0.262 \pm 0.014$ & $0.332 \pm 0.038$ & $0.322 \pm 0.017$ & $\mathbf{0.823} \pm 0.152$ & $0.348 \pm 0.015$ & $0.289 \pm 0.020$ & $0.566 \pm 0.007$ & $0.274 \pm 0.002$ & $0.295 \pm 0.017$ & $0.592 \pm 0.006$ \\
Zaleplon MPO & MPO & $0.422 \pm 0.017$ & $0.420 \pm 0.031$ & $0.459 \pm 0.013$ & $0.450 \pm 0.021$ & $0.476 \pm 0.008$ & $0.497 \pm 0.032$ & $0.430 \pm 0.009$ & $0.420 \pm 0.022$ & $0.495 \pm 0.056$ & $0.364 \pm 0.046$ & $0.443 \pm 0.021$ & $\mathbf{0.588} \pm 0.036$ \\
\midrule
\textbf{Mean} & 0--1 & $0.533$ & $0.526$ & $0.537$ & $0.624$ & $0.607$ & $\mathbf{0.763}$ & $0.662$ & $0.546$ & $0.701$ & $0.535$ & $0.555$ & $0.760$ \\
\textbf{Sum (0--22)} & PMO & $11.724$ & $11.571$ & $11.817$ & $13.717$ & $13.348$ & $\mathbf{16.795}$ & $14.557$ & $12.016$ & $15.420$ & $11.776$ & $12.211$ & $16.709$ \\
\textbf{Tasks won (/22)} & Score & $0$ & $0$ & $0$ & $0$ & $0$ & $\mathbf{9}$ & $3$ & $0$ & $1$ & $0$ & $0$ & $\mathbf{9}$ \\
\bottomrule
\end{tabular}%
}
\par\vspace{4pt}
\begin{minipage}{\linewidth}\footnotesize
Per-task means $\pm$ sample s.d. across five seeds (100--104) except for PrexSyn and ReaSyn v2 (100--102). Bold marks the highest mean per row. Wins include ties at 1.000. 
\end{minipage}
\end{table}
\end{landscape}

\begin{landscape}
\begin{table}[p]
\centering
\caption{\textbf{Top-10 AUC across 22 PMO tasks at 10,000 oracle calls.}}
\label{stab:pertask_10k}
\setlength{\tabcolsep}{3pt}
\resizebox{\linewidth}{!}{%
\begin{tabular}{@{}llccccccc@{\hspace{10pt}}cccc@{}}
\toprule
& & \multicolumn{7}{c}{\textbf{Unconstrained (no synthesis routes)}} & \multicolumn{4}{c}{\textbf{Synthesis-constrained (explicit routes)}} \\
\cmidrule(lr){3-9}\cmidrule(lr){10-13}
\textbf{PMO task} & \textbf{Type} & \textbf{Graph GA} & \textbf{GP BO (PMO)} & \textbf{REINVENT} & \textbf{MolGA} & \textbf{Genetic GFN} & \textbf{GP BO (2024)} & \textbf{f-RAG} & \textbf{SynGA} & \textbf{SynGBO} & \textbf{PrexSyn} & \textbf{\method} \\
\midrule
Albuterol sim. & Simil. & $0.883 \pm 0.013$ & $0.913 \pm 0.030$ & $0.888 \pm 0.014$ & $0.933 \pm 0.015$ & $0.936 \pm 0.006$ & $0.962 \pm 0.050$ & $0.965 \pm 0.016$ & $0.644 \pm 0.037$ & $0.949 \pm 0.030$ & $0.925 \pm 0.003$ & $\mathbf{0.987} \pm 0.004$ \\
Amlodipine MPO & MPO & $0.644 \pm 0.039$ & $0.573 \pm 0.015$ & $0.640 \pm 0.023$ & $0.687 \pm 0.032$ & $0.730 \pm 0.042$ & $0.693 \pm 0.050$ & $0.733 \pm 0.010$ & $0.580 \pm 0.031$ & $0.748 \pm 0.098$ & $0.771 \pm 0.043$ & $\mathbf{0.829} \pm 0.012$ \\
Celecoxib redisc. & Redisc. & $0.627 \pm 0.124$ & $0.715 \pm 0.056$ & $0.749 \pm 0.022$ & $0.595 \pm 0.037$ & $0.794 \pm 0.034$ & $\mathbf{0.883} \pm 0.004$ & $0.748 \pm 0.048$ & $0.441 \pm 0.018$ & $0.863 \pm 0.004$ & $0.814 \pm 0.004$ & $0.850 \pm 0.055$ \\
Deco hop & Hop & $0.630 \pm 0.015$ & $0.620 \pm 0.010$ & $0.671 \pm 0.077$ & $0.629 \pm 0.017$ & $0.669 \pm 0.065$ & $0.665 \pm 0.114$ & $\mathbf{0.912} \pm 0.010$ & $0.629 \pm 0.008$ & $0.764 \pm 0.120$ & $0.791 \pm 0.116$ & $0.852 \pm 0.023$ \\
DRD2 & Bioact. & $0.969 \pm 0.004$ & $0.920 \pm 0.065$ & $0.953 \pm 0.007$ & $0.983 \pm 0.002$ & $0.966 \pm 0.012$ & $0.971 \pm 0.044$ & $\mathbf{0.994} \pm 0.000$ & $0.976 \pm 0.005$ & $0.978 \pm 0.028$ & $0.932 \pm 0.004$ & $0.985 \pm 0.007$ \\
Fexofenadine MPO & MPO & $0.795 \pm 0.017$ & $0.730 \pm 0.014$ & $0.786 \pm 0.019$ & $0.851 \pm 0.040$ & $0.803 \pm 0.024$ & $0.841 \pm 0.027$ & $0.841 \pm 0.005$ & $0.770 \pm 0.010$ & $0.822 \pm 0.041$ & $0.843 \pm 0.039$ & $\mathbf{0.874} \pm 0.049$ \\
GSK3$\beta$ & Bioact. & $0.807 \pm 0.047$ & $0.853 \pm 0.041$ & $0.887 \pm 0.039$ & $0.842 \pm 0.049$ & $0.926 \pm 0.020$ & $0.878 \pm 0.025$ & $\mathbf{0.974} \pm 0.007$ & $0.816 \pm 0.064$ & $0.948 \pm 0.020$ & $0.923 \pm 0.019$ & $0.890 \pm 0.051$ \\
Isomers C7H8N2O2 & Isomer & $0.944 \pm 0.005$ & $0.865 \pm 0.049$ & $0.942 \pm 0.014$ & $0.961 \pm 0.017$ & $0.957 \pm 0.012$ & $0.985 \pm 0.012$ & $0.936 \pm 0.016$ & $0.819 \pm 0.029$ & $0.974 \pm 0.009$ & $0.948 \pm 0.001$ & $\mathbf{0.988} \pm 0.003$ \\
Isomers C9H10... & Isomer & $0.811 \pm 0.037$ & $0.805 \pm 0.040$ & $0.853 \pm 0.020$ & $0.886 \pm 0.023$ & $0.899 \pm 0.009$ & $\mathbf{0.900} \pm 0.031$ & $0.849 \pm 0.010$ & $0.749 \pm 0.048$ & $0.821 \pm 0.043$ & $0.849 \pm 0.024$ & $0.879 \pm 0.048$ \\
JNK3 & Bioact. & $0.594 \pm 0.138$ & $0.528 \pm 0.153$ & $0.760 \pm 0.134$ & $0.640 \pm 0.075$ & $0.779 \pm 0.101$ & $0.746 \pm 0.062$ & $0.894 \pm 0.020$ & $0.729 \pm 0.086$ & $\mathbf{0.898} \pm 0.018$ & $0.789 \pm 0.050$ & $0.859 \pm 0.080$ \\
Median 1 & Simil. & $0.289 \pm 0.015$ & $0.305 \pm 0.011$ & $0.360 \pm 0.014$ & $0.351 \pm 0.017$ & $0.373 \pm 0.022$ & $\mathbf{0.416} \pm 0.000$ & $0.343 \pm 0.013$ & $0.241 \pm 0.012$ & $0.357 \pm 0.001$ & $0.350 \pm 0.004$ & $0.356 \pm 0.002$ \\
Median 2 & Simil. & $0.281 \pm 0.032$ & $0.284 \pm 0.034$ & $0.276 \pm 0.010$ & $0.263 \pm 0.032$ & $0.274 \pm 0.008$ & $\mathbf{0.402} \pm 0.012$ & $0.305 \pm 0.019$ & $0.223 \pm 0.005$ & $0.349 \pm 0.002$ & $0.306 \pm 0.010$ & $0.350 \pm 0.001$ \\
Mestranol sim. & Simil. & $0.607 \pm 0.065$ & $0.633 \pm 0.053$ & $0.632 \pm 0.019$ & $0.774 \pm 0.055$ & $0.737 \pm 0.074$ & $0.910 \pm 0.092$ & $0.682 \pm 0.065$ & $0.527 \pm 0.112$ & $0.733 \pm 0.029$ & $0.669 \pm 0.082$ & $\mathbf{0.969} \pm 0.020$ \\
Osimertinib MPO & MPO & $0.829 \pm 0.009$ & $0.794 \pm 0.016$ & $0.834 \pm 0.004$ & $0.855 \pm 0.006$ & $0.857 \pm 0.009$ & $0.827 \pm 0.008$ & $0.872 \pm 0.008$ & $0.830 \pm 0.015$ & $0.863 \pm 0.022$ & $0.865 \pm 0.013$ & $\mathbf{0.878} \pm 0.011$ \\
Perindopril MPO & MPO & $0.534 \pm 0.024$ & $0.498 \pm 0.032$ & $0.524 \pm 0.014$ & $0.604 \pm 0.047$ & $0.597 \pm 0.015$ & $0.645 \pm 0.058$ & $0.653 \pm 0.009$ & $0.537 \pm 0.019$ & $0.743 \pm 0.042$ & $0.712 \pm 0.015$ & $\mathbf{0.747} \pm 0.051$ \\
QED & Prop. & $0.940 \pm 0.001$ & $0.938 \pm 0.002$ & $0.941 \pm 0.000$ & $0.942 \pm 0.001$ & $0.942 \pm 0.000$ & $0.942 \pm 0.001$ & $0.940 \pm 0.001$ & $0.938 \pm 0.001$ & $0.941 \pm 0.003$ & $0.936 \pm 0.001$ & $\mathbf{0.943} \pm 0.000$ \\
Ranolazine MPO & MPO & $0.729 \pm 0.019$ & $0.736 \pm 0.017$ & $0.773 \pm 0.014$ & $0.840 \pm 0.008$ & $0.789 \pm 0.013$ & $0.814 \pm 0.019$ & $0.806 \pm 0.004$ & $0.800 \pm 0.002$ & $0.834 \pm 0.016$ & $0.827 \pm 0.019$ & $\mathbf{0.860} \pm 0.028$ \\
Scaffold hop & Hop & $0.561 \pm 0.098$ & $0.550 \pm 0.056$ & $0.562 \pm 0.017$ & $0.545 \pm 0.033$ & $0.561 \pm 0.026$ & $0.576 \pm 0.136$ & $\mathbf{0.598} \pm 0.012$ & $0.534 \pm 0.008$ & $0.562 \pm 0.038$ & $0.570 \pm 0.042$ & $0.579 \pm 0.023$ \\
Sitagliptin MPO & MPO & $0.472 \pm 0.087$ & $0.438 \pm 0.083$ & $0.477 \pm 0.031$ & $\mathbf{0.717} \pm 0.047$ & $0.559 \pm 0.038$ & $0.561 \pm 0.092$ & $0.538 \pm 0.019$ & $0.338 \pm 0.019$ & $0.479 \pm 0.060$ & $0.455 \pm 0.022$ & $0.640 \pm 0.033$ \\
Thiothixene redisc. & Redisc. & $0.483 \pm 0.027$ & $0.525 \pm 0.012$ & $0.534 \pm 0.033$ & $0.513 \pm 0.036$ & $0.623 \pm 0.075$ & $\mathbf{0.685} \pm 0.029$ & $0.559 \pm 0.029$ & $0.430 \pm 0.051$ & $0.650 \pm 0.009$ & $0.637 \pm 0.050$ & $0.665 \pm 0.003$ \\
Troglitazone redisc. & Redisc. & $0.391 \pm 0.031$ & $0.415 \pm 0.018$ & $0.460 \pm 0.041$ & $0.493 \pm 0.123$ & $0.478 \pm 0.076$ & $\mathbf{0.802} \pm 0.147$ & $0.437 \pm 0.024$ & $0.326 \pm 0.015$ & $0.583 \pm 0.014$ & $0.522 \pm 0.011$ & $0.585 \pm 0.006$ \\
Zaleplon MPO & MPO & $0.480 \pm 0.020$ & $0.465 \pm 0.030$ & $0.549 \pm 0.016$ & $0.495 \pm 0.039$ & $0.563 \pm 0.009$ & $0.491 \pm 0.027$ & $0.484 \pm 0.008$ & $0.477 \pm 0.008$ & $0.546 \pm 0.023$ & $0.485 \pm 0.021$ & $\mathbf{0.611} \pm 0.049$ \\
\midrule
\textbf{Mean $\pm$ s.d.} & 0--1 & $0.650 \pm 0.010$ & $0.641 \pm 0.015$ & $0.684 \pm 0.008$ & $0.700 \pm 0.004$ & $0.719 \pm 0.006$ & $0.754 \pm 0.021$ & $0.730 \pm 0.006$ & $0.607 \pm 0.013$ & $0.746 \pm 0.009$ & $0.724 \pm 0.007$ & $\mathbf{0.781 \pm 0.009}$ \\
\textbf{Sum (0--22)} & PMO & $14.298$ & $14.104$ & $15.050$ & $15.397$ & $15.811$ & $16.597$ & $16.064$ & $13.355$ & $16.405$ & $15.918$ & $\mathbf{17.177}$ \\
\textbf{Mean rank (AUC)} & 1--11 & $8.91$ & $9.59$ & $6.95$ & $5.86$ & $5.09$ & $3.86$ & $4.73$ & $9.82$ & $3.86$ & $5.32$ & $\mathbf{2.00}$ \\
\textbf{Tasks won (/22)} & AUC & $0$ & $0$ & $0$ & $1$ & $0$ & $6$ & $4$ & $0$ & $1$ & $0$ & $\mathbf{10}$ \\
\bottomrule
\end{tabular}%
}
\par\vspace{4pt}
\begin{minipage}{\linewidth}\footnotesize
Per-task means $\pm$ sample s.d. across five seeds (100--104) except for PrexSyn (100--102). Bold marks the highest mean per row. Early stops are carried forward (Supplementary Note~2).
\end{minipage}
\end{table}
\end{landscape}

\begin{landscape}
\begin{table}[p]
\centering
\caption{\textbf{Final top-10 score across 22 PMO tasks at 10,000 oracle calls.}}
\label{stab:final_10k}
\setlength{\tabcolsep}{3pt}
\resizebox{\linewidth}{!}{%
\begin{tabular}{@{}llccccccc@{\hspace{10pt}}cccc@{}}
\toprule
& & \multicolumn{7}{c}{\textbf{Unconstrained (no synthesis routes)}} & \multicolumn{4}{c}{\textbf{Synthesis-constrained (explicit routes)}} \\
\cmidrule(lr){3-9}\cmidrule(lr){10-13}
\textbf{PMO task} & \textbf{Type} & \textbf{Graph GA} & \textbf{GP BO (PMO)} & \textbf{REINVENT} & \textbf{MolGA} & \textbf{Genetic GFN} & \textbf{GP BO (2024)} & \textbf{f-RAG} & \textbf{SynGA} & \textbf{SynGBO} & \textbf{PrexSyn} & \textbf{\method} \\
\midrule
Albuterol sim. & Simil. & $\mathbf{1.000} \pm 0.000$ & $\mathbf{1.000} \pm 0.000$ & $\mathbf{1.000} \pm 0.000$ & $\mathbf{1.000} \pm 0.000$ & $0.998 \pm 0.005$ & $0.978 \pm 0.050$ & $\mathbf{1.000} \pm 0.000$ & $0.745 \pm 0.066$ & $0.988 \pm 0.028$ & $\mathbf{1.000} \pm 0.000$ & $\mathbf{1.000} \pm 0.000$ \\
Amlodipine MPO & MPO & $0.734 \pm 0.045$ & $0.639 \pm 0.005$ & $0.768 \pm 0.055$ & $0.773 \pm 0.058$ & $0.830 \pm 0.049$ & $0.705 \pm 0.053$ & $0.800 \pm 0.028$ & $0.627 \pm 0.055$ & $0.798 \pm 0.107$ & $\mathbf{0.906} \pm 0.000$ & $0.879 \pm 0.002$ \\
Celecoxib redisc. & Redisc. & $0.762 \pm 0.180$ & $0.887 \pm 0.018$ & $0.892 \pm 0.006$ & $0.663 \pm 0.053$ & $0.892 \pm 0.006$ & $\mathbf{0.895} \pm 0.000$ & $0.852 \pm 0.081$ & $0.505 \pm 0.033$ & $0.894 \pm 0.001$ & $\mathbf{0.895} \pm 0.000$ & $0.871 \pm 0.052$ \\
Deco hop & Hop & $0.664 \pm 0.017$ & $0.646 \pm 0.018$ & $0.756 \pm 0.122$ & $0.644 \pm 0.026$ & $0.745 \pm 0.131$ & $0.675 \pm 0.121$ & $\mathbf{0.960} \pm 0.019$ & $0.642 \pm 0.011$ & $0.802 \pm 0.146$ & $0.948 \pm 0.061$ & $0.866 \pm 0.022$ \\
DRD2 & Bioact. & $1.000 \pm 0.000$ & $1.000 \pm 0.000$ & $\mathbf{1.000} \pm 0.000$ & $1.000 \pm 0.000$ & $1.000 \pm 0.000$ & $0.993 \pm 0.012$ & $1.000 \pm 0.000$ & $1.000 \pm 0.000$ & $1.000 \pm 0.000$ & $1.000 \pm 0.000$ & $1.000 \pm 0.000$ \\
Fexofenadine MPO & MPO & $0.874 \pm 0.026$ & $0.784 \pm 0.023$ & $0.908 \pm 0.050$ & $0.897 \pm 0.038$ & $0.873 \pm 0.025$ & $0.851 \pm 0.028$ & $0.880 \pm 0.006$ & $0.807 \pm 0.017$ & $0.854 \pm 0.049$ & $\mathbf{0.925} \pm 0.067$ & $0.904 \pm 0.060$ \\
GSK3$\beta$ & Bioact. & $0.939 \pm 0.061$ & $0.948 \pm 0.020$ & $0.978 \pm 0.029$ & $0.913 \pm 0.047$ & $0.988 \pm 0.011$ & $0.892 \pm 0.026$ & $\mathbf{0.998} \pm 0.004$ & $0.895 \pm 0.038$ & $0.981 \pm 0.021$ & $0.994 \pm 0.010$ & $0.918 \pm 0.050$ \\
Isomers C7H8N2O2 & Isomer & $0.998 \pm 0.006$ & $0.980 \pm 0.038$ & $\mathbf{1.000} \pm 0.000$ & $0.997 \pm 0.007$ & $0.989 \pm 0.011$ & $0.995 \pm 0.011$ & $0.987 \pm 0.008$ & $0.929 \pm 0.013$ & $\mathbf{1.000} \pm 0.000$ & $\mathbf{1.000} \pm 0.000$ & $\mathbf{1.000} \pm 0.000$ \\
Isomers C9H10... & Isomer & $0.904 \pm 0.029$ & $0.914 \pm 0.029$ & $0.914 \pm 0.029$ & $\mathbf{0.939} \pm 0.000$ & $\mathbf{0.939} \pm 0.000$ & $0.910 \pm 0.027$ & $0.894 \pm 0.011$ & $0.830 \pm 0.029$ & $0.878 \pm 0.029$ & $\mathbf{0.939} \pm 0.000$ & $0.914 \pm 0.035$ \\
JNK3 & Bioact. & $0.771 \pm 0.147$ & $0.694 \pm 0.213$ & $0.924 \pm 0.098$ & $0.709 \pm 0.092$ & $\mathbf{0.956} \pm 0.050$ & $0.758 \pm 0.064$ & $0.952 \pm 0.013$ & $0.832 \pm 0.100$ & $0.952 \pm 0.017$ & $0.925 \pm 0.070$ & $0.898 \pm 0.092$ \\
Median 1 & Simil. & $0.324 \pm 0.021$ & $0.332 \pm 0.016$ & $0.412 \pm 0.026$ & $0.375 \pm 0.023$ & $0.415 \pm 0.034$ & $\mathbf{0.419} \pm 0.000$ & $0.359 \pm 0.015$ & $0.273 \pm 0.026$ & $0.366 \pm 0.000$ & $0.383 \pm 0.000$ & $0.359 \pm 0.003$ \\
Median 2 & Simil. & $0.324 \pm 0.022$ & $0.311 \pm 0.033$ & $0.323 \pm 0.016$ & $0.283 \pm 0.033$ & $0.304 \pm 0.011$ & $\mathbf{0.407} \pm 0.012$ & $0.324 \pm 0.020$ & $0.244 \pm 0.017$ & $0.364 \pm 0.000$ & $0.356 \pm 0.006$ & $0.356 \pm 0.001$ \\
Mestranol sim. & Simil. & $0.738 \pm 0.099$ & $0.783 \pm 0.132$ & $0.800 \pm 0.079$ & $0.924 \pm 0.053$ & $0.867 \pm 0.093$ & $0.934 \pm 0.095$ & $0.775 \pm 0.100$ & $0.636 \pm 0.195$ & $0.811 \pm 0.029$ & $0.861 \pm 0.124$ & $\mathbf{1.000} \pm 0.000$ \\
Osimertinib MPO & MPO & $0.865 \pm 0.011$ & $0.825 \pm 0.005$ & $0.894 \pm 0.009$ & $0.888 \pm 0.010$ & $0.893 \pm 0.012$ & $0.834 \pm 0.008$ & $0.907 \pm 0.007$ & $0.854 \pm 0.017$ & $0.891 \pm 0.028$ & $\mathbf{0.920} \pm 0.015$ & $0.898 \pm 0.017$ \\
Perindopril MPO & MPO & $0.603 \pm 0.022$ & $0.559 \pm 0.043$ & $0.612 \pm 0.012$ & $0.658 \pm 0.058$ & $0.671 \pm 0.025$ & $0.657 \pm 0.062$ & $0.719 \pm 0.019$ & $0.596 \pm 0.078$ & $0.784 \pm 0.036$ & $\mathbf{0.816} \pm 0.010$ & $0.780 \pm 0.048$ \\
QED & Prop. & $0.948 \pm 0.000$ & $0.947 \pm 0.000$ & $0.948 \pm 0.000$ & $0.948 \pm 0.000$ & $0.948 \pm 0.000$ & $0.948 \pm 0.001$ & $0.948 \pm 0.000$ & $0.948 \pm 0.000$ & $0.948 \pm 0.001$ & $0.948 \pm 0.000$ & $\mathbf{0.948} \pm 0.000$ \\
Ranolazine MPO & MPO & $0.796 \pm 0.021$ & $0.801 \pm 0.011$ & $0.865 \pm 0.014$ & $0.885 \pm 0.012$ & $0.840 \pm 0.011$ & $0.822 \pm 0.020$ & $0.851 \pm 0.008$ & $0.827 \pm 0.006$ & $0.859 \pm 0.021$ & $\mathbf{0.914} \pm 0.019$ & $0.888 \pm 0.035$ \\
Scaffold hop & Hop & $0.637 \pm 0.158$ & $0.640 \pm 0.165$ & $0.644 \pm 0.023$ & $0.570 \pm 0.036$ & $0.617 \pm 0.042$ & $0.583 \pm 0.140$ & $\mathbf{0.645} \pm 0.015$ & $0.551 \pm 0.015$ & $0.592 \pm 0.050$ & $0.611 \pm 0.056$ & $0.601 \pm 0.039$ \\
Sitagliptin MPO & MPO & $0.613 \pm 0.142$ & $0.614 \pm 0.109$ & $0.589 \pm 0.065$ & $\mathbf{0.830} \pm 0.032$ & $0.770 \pm 0.050$ & $0.574 \pm 0.095$ & $0.676 \pm 0.036$ & $0.421 \pm 0.038$ & $0.551 \pm 0.063$ & $0.615 \pm 0.096$ & $0.747 \pm 0.072$ \\
Thiothixene redisc. & Redisc. & $0.588 \pm 0.052$ & $0.643 \pm 0.011$ & $0.666 \pm 0.026$ & $0.595 \pm 0.076$ & $\mathbf{0.771} \pm 0.145$ & $0.694 \pm 0.030$ & $0.621 \pm 0.037$ & $0.487 \pm 0.076$ & $0.670 \pm 0.007$ & $0.721 \pm 0.043$ & $0.672 \pm 0.005$ \\
Troglitazone redisc. & Redisc. & $0.464 \pm 0.037$ & $0.495 \pm 0.039$ & $0.608 \pm 0.075$ & $0.632 \pm 0.172$ & $0.630 \pm 0.092$ & $\mathbf{0.823} \pm 0.152$ & $0.498 \pm 0.039$ & $0.354 \pm 0.027$ & $0.608 \pm 0.024$ & $0.593 \pm 0.022$ & $0.600 \pm 0.005$ \\
Zaleplon MPO & MPO & $0.534 \pm 0.028$ & $0.513 \pm 0.025$ & $0.624 \pm 0.037$ & $0.535 \pm 0.062$ & $0.630 \pm 0.014$ & $0.499 \pm 0.030$ & $0.539 \pm 0.026$ & $0.519 \pm 0.006$ & $0.579 \pm 0.031$ & $0.578 \pm 0.032$ & $\mathbf{0.667} \pm 0.066$ \\
\midrule
\textbf{Mean} & 0--1 & $0.731$ & $0.725$ & $0.778$ & $0.757$ & $0.799$ & $0.766$ & $0.781$ & $0.660$ & $0.780$ & $\mathbf{0.811}$ & $0.808$ \\
\textbf{Sum (0--22)} & PMO & $16.081$ & $15.958$ & $17.125$ & $16.659$ & $17.568$ & $16.847$ & $17.186$ & $14.521$ & $17.168$ & $\mathbf{17.850}$ & $17.769$ \\
\textbf{Tasks won (/22)} & Score & $1$ & $1$ & $3$ & $3$ & $3$ & $4$ & $4$ & $0$ & $1$ & $\mathbf{9}$ & $5$ \\
\bottomrule
\end{tabular}%
}
\par\vspace{4pt}
\begin{minipage}{\linewidth}\footnotesize
Per-task means $\pm$ sample s.d. across five seeds (100--104) except for PrexSyn (100--102). Bold marks the highest mean per row. Wins include ties at 1.000. Early stops are carried forward (Supplementary Note~2).
\end{minipage}
\end{table}
\end{landscape}

\begin{table}[htbp]
\centering
\caption{\textbf{Fixed hyperparameters and per-round reaction budgets in \method.}}
\label{stab:hparams}
\small
\resizebox{\linewidth}{!}{%
\begin{tabular}{@{}lll@{}}
\toprule
\textbf{Module} & \textbf{Parameter} & \textbf{Value} \\
\midrule
GP surrogate & Count Morgan FP / chemical properties & $2{,}048$ count bins, radius 2 / $18$ standardized \\
& Property weight $w$ / lengthscale $\ell$ & $w \in [0, 0.40]$, $\ell \in [0.25, 6.0]$ (Supplementary Note~3) \\
& Variance floor $\sigma_{\min}^2$ & Eq.~\ref{eq:varfloor} in Supplementary Note~3 \\
& Max GP train size / MC draws $M$ & $1{,}000$ (256 top + 744 historical) / $64$ \\
\midrule
Role IVF index & Hash dim $D$ / centroids $C$ & $128$ / $\min(N_{r,p}, \mathrm{clip}(\lfloor 2\sqrt{N_{r,p}}\rfloor, 16, 4096))$ \\
& Probe count $n_{\mathrm{probe}}$ / scan cap $M_{\max}$ & $48$ / $32{,}768$ \\
& Zero-step single-block queries & $8$ queries $\times$ $24$ blocks (1 signed, 4 elite 85/15, 3 compact 50/50) \\
\midrule
Route evolver & Generations / beam width / call budget & $6$ / $24$ / $2{,}680$ \texttt{RunReactants} calls (2 binary, 1 unary) \\
& Beam diversity penalty / offspring quota & $-0.25 \times$ max Tanimoto across $[\alpha, \mu{+}0.75s, \mu{+}1.5s, \mu]$ / up to $50\%$ \\
& Initial operator shares (regrow/cross/int/leaf/grow) & $20\% / 25\% / 15\% / 20\% / 20\%$ (75\% contrastive / 25\% elite query) \\
& Seed pool per round & Up to 16 top observed + 4 fresh random trees \\
\midrule
Outer loop & Founders / global budget / local budget & $10$ / $320$ calls / $200$ calls \\
& Hard per-round ceiling / persistent frontier & $3{,}200$ calls / max $1{,}024$ (768 top + up to 16/channel + random fill) \\
& Bemis--Murcko scaffold cap / batch size $q$ & $\le 2$ / $1$ ($n\le 100$), $2$ (1k), $10$ (10k) \\
\bottomrule
\end{tabular}%
}\par
\par\vspace{3pt}
\begin{minipage}{\linewidth}\footnotesize
PMO and catalogue-scaling runs use this configuration, changing only batch size $q = 10$ in 10,000-call runs. Docking runs additionally apply the shared 50-heavy-atom cap and $1.25$ divisor for the composite score.
\end{minipage}
\end{table}

\end{document}